\documentclass[sigconf, screen]{acmart}

\renewcommand\footnotetextcopyrightpermission[1]{}
\usepackage{algorithm}
\usepackage{algpseudocode}
\usepackage{amsmath}
\usepackage{amssymb}  
\usepackage{multirow} 

\usepackage{graphicx}
\usepackage{booktabs}
\usepackage{caption}
\usepackage{subcaption}
\usepackage{hyperref}
\usepackage{float}

\AtBeginDocument{
    \hypersetup{
        colorlinks=true,
        linkcolor=blue,
        filecolor=blue,
        urlcolor=blue,
        citecolor=cyan
    }
}

\usepackage{amsthm}

\theoremstyle{plain}
\newtheorem{theorem}{Theorem}[section]
\newtheorem{proposition}[theorem]{Proposition}

\newtheorem{corollary}[theorem]{Corollary}

\theoremstyle{definition}

\theoremstyle{remark}

\acmConference[Preprint]{arXiv}{arXiv}{2026} 
\acmYear{}
\copyrightyear{}

\begin{document}

\title[OT-FGNet]{Interpretable Multimodal Data Fusion via Optimal Transport Alignment and Feature Graph Embedding}

\author{Tiantian Yang}
\authornote{Corresponding author}
\affiliation{
  \department{Mathematics and Statistical Science}   
  \institution{University of Idaho}
  \city{Moscow}
  \state{Idaho}
  \country{USA}
}
\email{tyang@uidaho.edu}

\renewcommand{\shortauthors}{Yang}

\begin{abstract}
Integrating heterogeneous modalities can improve prediction by combining complementary information, but unequal feature dimensions and complex dependencies complicate the construction of informative and interpretable representations. We propose the \textbf{O}ptimal \textbf{T}ransport \textbf{F}eature \textbf{G}raph \textbf{Net}work (\textbf{OT-FGNet}), an interpretable multimodal data fusion framework for prediction from heterogeneous modalities measured on matched subjects. The framework uses normalized feature-level optimal transport to align non-reference modalities to a common reference, constructs a joint directed weighted feature graph using XGBoost, and learns a graph-embedded feature representation, followed by a residual deep feedforward network for prediction. We establish convex combination and range preservation properties of the alignment and, under uniform feature masses, sample-wise mean preservation and contraction under convex functions, including variance contraction across features. A transport-based attribution procedure maps aligned-feature importance back to the original variables while conserving total importance within each modality. Experiments on three multi-omics cancer classification datasets demonstrate the overall predictive advantages of OT-FGNet over representative existing methods. Ablation studies support the contributions of the framework components, with the complete model achieving the highest mean accuracy among the evaluated ablation variants across all three datasets. Sensitivity analyses further support the use of absolute cosine cost and moderate entropy regularization. OT-FGNet connects mathematically characterized feature alignment, supervised graph learning, deep neural prediction, and interpretation in the original feature spaces.
\end{abstract}


\maketitle

\section{Introduction}

Modern scientific and technological studies increasingly collect multiple types of measurements on the same observational units. Examples arise in healthcare through imaging, clinical, and molecular data, in human communication through speech, facial expressions, and language, and in engineered systems through measurements from multiple sensors. These sources can provide complementary information about a common outcome, motivating multimodal learning as a general approach to prediction from heterogeneous data \cite{Baltrusaitis2019Multimodal, Zhao2024DeepFusion}. Effective integration must accommodate differences in measurement scale, feature dimension, and information content, together with nonlinear dependencies within and across modalities. Moreover, matching observations across modalities does not establish a one-to-one correspondence between their variables. When the combined feature dimension is large relative to the sample size, learning these relationships while retaining a clear connection to the original measured variables becomes particularly challenging. 

Deep learning offers several strategies for integrating heterogeneous modalities through learned representations. In multi-omics analysis, these include feedforward and graph neural networks, autoencoders, and generative models that combine information across molecular and imaging measurements \cite{Ballard2024MultiomicsReview}. Early multimodal deep networks learned shared representations and used information from one modality to improve feature learning in another \cite{Ngiam2011MultimodalDL}. Tensor Fusion Network explicitly represents interactions among language, visual, and acoustic embeddings through tensor products \cite{Zadeh2017TFN}. The Multimodal Transformer uses directional cross-modal attention to learn dependencies between sequences without requiring explicit temporal alignment \cite{Tsai2019MulT}, while attention bottlenecks restrict information exchange between modality-specific streams to a small set of latent units \cite{Nagrani2021MBT}. For integration across heterogeneous data sources, Xu and Qu \cite{Xu2026R2} propose representation retrieval learning, which combines selectively shared representations with source-specific predictors to accommodate covariate shift and posterior heterogeneity, with a blockwise extension for missing modalities. These approaches illustrate how shared representations, interaction modeling, and structured information exchange can support prediction from heterogeneous data. However, learning informative latent representations does not necessarily establish explicit correspondences among the original features or provide a direct mechanism for tracing predictive importance back to them.

Graph-based learning provides a natural framework for incorporating relational structure into prediction \cite{Zhou2020GNNReview,Wu2021GNNSurvey}. In multi-omics integration, graph design determines whether relationships are modeled among subjects or features, how edges are obtained, and when modalities are combined \cite{Valous2024GraphMultiomics,Alif2026GraphDesigns}. For high-dimensional predictors, graph-embedded deep feedforward networks use a feature graph to constrain neural connections \cite{Kong2018GEDFN}, and forgeNet constructs predictive feature graphs from tree ensembles \cite{Kong2020ForgeNet}. More recently, engGNN combines externally specified biological graphs with data-derived feature graphs \cite{Yang2026EngGNN}. MaGNet integrates local and higher-order graph information and provides an interpretation model for influential graph structures \cite{Zhou2025MaGNet}. In multi-omics prediction, MOGONET learns from modality-specific sample-similarity graphs and combines predictions through cross-modality label relationships \cite{Wang2021MOGONET}, whereas TF-DWGNet integrates representations from separate directed weighted feature graphs through tensor fusion \cite{Yang2026TFDWGNet}. Other feature-based approaches explicitly model cross-omics relationships: AMOGEL combines label-informed association-rule graphs with biological priors \cite{Tan2025AMOGEL}, while SynOmics uses intra-omics and cross-omics bipartite networks for parallel representation learning \cite{Alif2025SynOmics}. These developments demonstrate the value of graph-based multimodal learning and motivate further investigation into how feature-level alignment can facilitate joint supervised graph construction across heterogeneous feature spaces.

Optimal transport (OT) provides weighted correspondences between distributions by minimizing a specified transport cost \cite{Peyre2019OT}, with entropy regularization enabling efficient computation through Sinkhorn scaling \cite{Cuturi2013Sinkhorn}. OT has been used for domain adaptation \cite{Courty2017DomainAdaptation}, while CO-optimal transport jointly estimates sample and feature correspondences between heterogeneous data matrices \cite{Redko2020COOT}. In single-cell analysis, SCOT aligns unpaired measurements through Gromov--Wasserstein transport \cite{Demetci2022SCOT}, scConfluence combines autoencoders with regularized inverse OT \cite{Samaran2024ScConfluence}, and moscot supports multimodal cell mapping across time and space \cite{Klein2025Moscot}. For spatial multi-omics analysis, MGW \cite{halmos2026riemannian} learns modality-specific Riemannian metrics through neural fields and aligns the resulting geodesic structures using Gromov--Wasserstein transport. OTMODE uses cell-to-cell transport to construct aligned expression profiles across biological conditions for differential-feature analysis within individual omics modalities \cite{Su2026OTMODE}. 
COSIME incorporates learnable transport into neural prediction and evaluates feature importance and interactions across views \cite{Choi2025COSIME}. OT also contributes to graph representation learning. Wasserstein Weisfeiler--Lehman kernels compare distributions of node representations across graphs \cite{Togninalli2019WWL}, while OT-GNN constructs graph representations using transport distances to learned prototype distributions \cite{Chen2021OTGNN}. Although these studies demonstrate the flexibility of OT in heterogeneous data integration and graph learning, they address different alignment objects, representation structures, and analytical objectives.

Despite these advances, several methodological gaps remain in predictive learning from heterogeneous modalities measured on matched subjects. \textit{First,} establishing explicit feature-level correspondences across modalities with unequal feature dimensions remains challenging, particularly when predefined biological or structural correspondences are unavailable. \textit{Second,} how to use such correspondences to construct a joint supervised feature graph that captures predictive relationships both within and across modalities warrants further investigation. \textit{Third,} the mathematical effects of transport alignment on the resulting feature representations and the connection between importance in the aligned space and importance in the original feature spaces remain insufficiently characterized in the context of graph-embedded multimodal prediction. Addressing these gaps requires a framework that connects feature alignment, supervised graph learning, and interpretable prediction, supported by a mathematical characterization of the alignment and attribution procedures.

To address these gaps, we propose the \textbf{O}ptimal \textbf{T}ransport \textbf{F}eature \textbf{G}raph \textbf{Net}work (\textbf{OT-FGNet}), an interpretable framework for multimodal data fusion and prediction from heterogeneous modalities measured on matched subjects. The proposed framework exploits the matched observations to compare feature profiles directly across modalities. Normalized feature-level transport represents each non-reference modality through weighted combinations of its original features, indexed by the features of a reference modality. The resulting modality-specific representations are retained separately and combined for joint directed weighted feature graph construction using XGBoost. A graph-embedded neural layer subsequently incorporates the learned feature relationships into feature representations, which are passed to a residual deep feedforward network for prediction. The transport mappings enable feature importance to be traced back to the original variables.
The methodological contributions of this study are threefold:
\begin{enumerate}
    \item \textbf{Transport-based feature alignment and joint graph learning.} OT-FGNet connects normalized feature-level transport with joint supervised feature graph construction, graph-embedded feature learning, and deep neural prediction, accommodating unequal feature dimensions without requiring predefined one-to-one feature correspondences.

    \item \textbf{Mathematical characterization of the aligned representation.} We establish the convex combination and range preservation properties of OT alignment and, under uniform feature masses, sample-wise mean preservation and contraction under convex functions, including variance contraction across features. These results provide a mathematical understanding of how transport alignment transforms and averages information across features.

    \item \textbf{Feature-level interpretability through transport-based back-attribution.} We formulate a feature attribution procedure that maps feature importance from the aligned representation back to the original feature spaces while conserving total importance within each modality.
\end{enumerate}

\noindent Empirical evaluations on three multi-omics cancer classification datasets demonstrate the overall predictive advantages of OT-FGNet over representative existing methods. Ablation studies assess the contributions of individual framework components, while sensitivity analyses investigate the effects of entropy regularization and alternative transport specifications.

The remainder of the paper is organized as follows. Section~2 presents OT-FGNet, its mathematical properties, and the feature-attribution procedure. Section~3 describes the datasets and experimental settings. Section~4 reports predictive performance, ablation experiments, sensitivity analyses, and feature interpretation. Section~5 concludes.

\section{Methodology}

\subsection{Problem Setting}

Let $X_1\in\mathbb{R}^{n\times p_1}$, $X_2\in\mathbb{R}^{n\times p_2}$, and $X_3\in\mathbb{R}^{n\times p_3}$ denote three data modalities measured on the same $n$ samples, where $p_k$ is the number of features in modality $k$, $k\in\{1,2,3\}$. Let $Y=(y_1,\ldots,y_n)^\top$ denote the observed responses, where $y_s\in\{1,\ldots,C\}$ for a classification problem with $C$ classes. The objective is to learn a predictive model that combines complementary information across modalities while retaining interpretable connections to the original features.

Although the samples are matched across modalities, their feature sets and dimensions may differ, and predefined feature correspondences may not be available. We use optimal transport (OT) to align the feature spaces of $X_1$ and $X_3$ with that of $X_2$, which serves as the reference modality. Although presented for three modalities, the same formulation can accommodate additional modalities by aligning each non-reference modality to a common reference feature space.

In the multi-omics applications, $X_1$, $X_2$, and $X_3$ correspond to DNA methylation, mRNA, and miRNA data, respectively. We select mRNA as the reference modality because gene expression provides a biologically interpretable intermediate molecular layer linking regulatory mechanisms, including DNA methylation and miRNA regulation, to downstream molecular phenotypes.

\begin{table}[htbp]
\caption{Key notations used in the OT-FGNet framework.}
\label{tab:notation}
\centering
\small
\setlength{\tabcolsep}{3pt}
\renewcommand{\arraystretch}{1.05}
\begin{tabular}{@{}lp{0.63\columnwidth}@{}}
\toprule
\textbf{Notation} & \textbf{Description} \\
\midrule
\multicolumn{2}{@{}l}{\textit{Multimodal data}} \\
$X_k\in\mathbb{R}^{n\times p_k}$ & Data matrix of modality $k$ \\
$n$ & Number of matched samples \\
$p_k$ & Number of features in modality $k$ \\
$X_2$ & Reference modality \\
$Y$, $\hat{Y}$ & Observed and predicted class labels \\
\addlinespace
\multicolumn{2}{@{}l}{\textit{Optimal transport alignment}} \\
$C_{k2}$ & Feature-level transport cost matrix \\
$T_{k2}^{*}$ & Entropy-regularized transport plan \\
$\gamma$ & Entropy regularization parameter \\
$Q_{k2}$ & Normalized transport plan \\
$\widetilde{X}_k$ & OT-aligned representation of modality $k$ \\
$X_{\mathrm{OT}}$ & Combined OT-aligned representation \\
\addlinespace
\multicolumn{2}{@{}l}{\textit{Joint feature graph construction}} \\
$G^*=(V^*,E^*)$ & Joint directed weighted feature graph \\
$p^*$ & Number of retained feature nodes \\
$X_{\mathrm{OT}}^*$ & Reduced OT-aligned predictor matrix \\
$A$ & Directed weighted adjacency matrix \\
$\widetilde{A}$ & Adjacency matrix with self-loops \\
$\widetilde{A}_{\mathrm{norm}}$ & Normalized adjacency matrix \\
\addlinespace
\multicolumn{2}{@{}l}{\textit{Graph-embedded feature learning}} \\
$W_{\mathrm{in}}$ & Trainable first-layer weight matrix \\
$W_G$ & Effective graph-constrained weight matrix \\
$H_1$ & Graph-embedded hidden representation \\
$\odot$ & Element-wise (Hadamard) product \\
\addlinespace
\multicolumn{2}{@{}l}{\textit{Feature attribution}} \\
$IF_{r,\mathrm{in}}$, $IF_{r,\mathrm{out}}$ & Incoming and outgoing connection importance \\
$IF_r$ & Overall importance of retained feature $r$ \\
$IF_k^{\mathrm{OT}}$ & Aligned-feature importance vector \\
$IF_k^{\mathrm{orig}}$ & Original-feature importance vector \\
\bottomrule
\end{tabular}
\end{table}

\begin{table}[htbp]
\caption{Abbreviations of methods, comparison models, and OT-FGNet variants.}
\label{tab:abbrev}
\centering
\small
\setlength{\tabcolsep}{3pt}
\renewcommand{\arraystretch}{1.05}
\begin{tabular}{@{}ll@{}}
\toprule
\textbf{Abbreviation} & \textbf{Description} \\
\midrule
OT & Optimal transport \\
EMD & Earth Mover's Distance \\
RMSE & Root mean squared error \\
GNN & Graph neural network \\
RF & Random forest \\
XGBoost & eXtreme Gradient Boosting \\
DFN & Deep feedforward network \\
GCN & Graph convolutional network \\
GEDFN & Graph-embedded deep feedforward network \\
TF-DWGNet & Tensor fusion directed weighted GNN \\
OT-FGNet & Optimal Transport Feature Graph Network \\
$\mathrm{FGNet}_{\text{no-ot}}$ & OT-FGNet without OT alignment \\
$\mathrm{OT\text{-}FGNet}_{\text{sep}}$ & OT-FGNet with separate feature graphs \\
$\mathrm{OT\text{-}FGNet}_{\text{gcn}}$ & OT-FGNet with GCN replacing GEDFN \\
$\mathrm{OT\text{-}FGNet}_{\text{bary}}$ & OT-FGNet with a common OT barycenter \\
$\mathrm{OT\text{-}FGNet}_{\text{rf}}$ & OT-FGNet with RF-based graph construction \\
$\mathrm{OT\text{-}FGNet}_{\text{corr}}$ & OT-FGNet with correlation cost \\
$\mathrm{OT\text{-}FGNet}_{\text{emd}}$ & OT-FGNet with unregularized EMD \\
$\mathrm{OT\text{-}FGNet}_{\text{rmse}}$ & OT-FGNet with RMSE cost \\
\bottomrule
\end{tabular}
\end{table}

\subsection{Framework Overview}

The proposed OT-FGNet framework combines optimal transport alignment, graph-embedded feature learning, and deep neural prediction to enable interpretable multimodal data fusion. The framework consists of four main components:

(i) an \textbf{OT alignment module} represents the non-reference modalities $X_1$ and $X_3$ in a feature space indexed by the reference modality $X_2$, (ii) an \textbf{XGBoost-based graph construction module} identifies informative features from the combined OT-aligned representation and constructs a joint supervised directed weighted feature graph, (iii) a \textbf{graph-embedded feature learning module} incorporates the learned graph by constraining and weighting connections between the input features and their hidden representations, and (iv) a \textbf{deep feedforward network (DFN) prediction module} with residual blocks uses the graph-embedded representation for final prediction.

\begin{figure*}[htbp]
\centering
    \addtolength{\leftskip} {-2.6cm} 
    \addtolength{\rightskip}{-2.6cm} 
\includegraphics[width=0.9\textwidth]{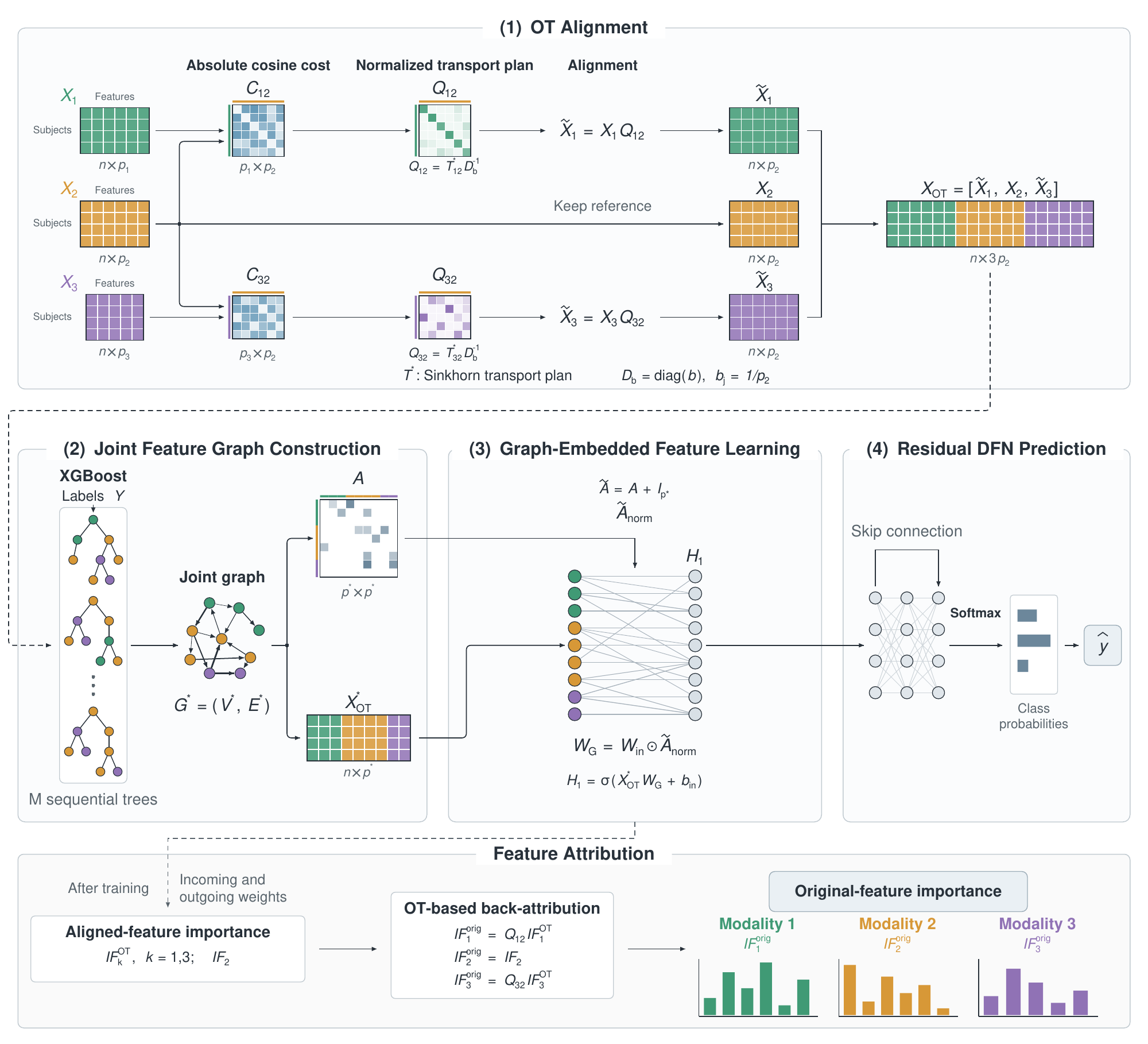}
\caption{Overview of OT-FGNet for multimodal data fusion, prediction, and feature attribution. The framework consists of four components: (1) OT alignment to a common reference feature space, (2) joint directed weighted feature graph construction using XGBoost, (3) graph-embedded feature learning, and (4) residual DFN prediction. Modules (3) and (4) are trained jointly, followed by transport-based feature attribution to the original feature spaces. The displayed matrices, graphs, and importance scores are illustrative. \label{fig:OT-FGNet}}
\end{figure*}

In addition to prediction, OT-FGNet provides feature-level interpretation by attributing importance derived from the learned graph-constrained weights back to the original feature spaces. Algorithm~\ref{alg:OT-FGNet} summarizes the overall procedure, and Figure~\ref{fig:OT-FGNet} illustrates the proposed framework. Key notations and model abbreviations used throughout the manuscript are summarized in Tables~\ref{tab:notation} and~\ref{tab:abbrev}, respectively.

\begin{algorithm}[htbp]
\caption{OT-FGNet}
\label{alg:OT-FGNet}
\small
\begin{algorithmic}[1]
\Require Matched multimodal data $\{X_k\in\mathbb{R}^{n\times p_k}\}_{k=1}^{3}$ and observed multiclass responses $Y$ for fitting
\Ensure Predicted labels $\widehat{Y}$ and importance scores $\{IF_k^{\mathrm{orig}}\}_{k=1}^{3}$

\Statex \quad \textit{(1) OT alignment}
\State Select $X_2$ as the reference modality
\For{$k\in\{1,3\}$}
    \State Compute the absolute cosine cost matrix $C_{k2}$
    \State Estimate $T_{k2}^{*}$ using Sinkhorn scaling
    \State Normalize transport: $Q_{k2}=T_{k2}^{*}D_{\mathbf b}^{-1}$
    \State Align features: $\widetilde{X}_k=X_kQ_{k2}$
\EndFor
\State Concatenate: $X_{\mathrm{OT}}=[\widetilde{X}_1,X_2,\widetilde{X}_3]$

\Statex \quad \textit{(2) Joint feature graph construction}
\State Fit XGBoost using $X_{\mathrm{OT}}$ and $Y$
\State Construct $G^*=(V^*,E^*)$ and adjacency matrix $A$
\State Retain graph-associated features to obtain $X_{\mathrm{OT}}^*$

\Statex \quad \textit{(3) Graph-embedded feature learning}
\State Add self-loops: $\widetilde{A}=A+I_{p^*}$
\State Normalize adjacency: $\widetilde{A}_{\mathrm{norm}}=\widetilde{D}^{-1/2}\widetilde{A}\widetilde{D}^{-1/2}$
\State Constrain weights: $W_G=W_{\mathrm{in}}\odot\widetilde{A}_{\mathrm{norm}}$
\State Embed features: $H_1=\sigma(X_{\mathrm{OT}}^*W_G+b_{\mathrm{in}})$

\Statex \quad \textit{(4) Residual DFN prediction}
\State Construct the residual DFN with input $H_1$
\State Train the graph-embedded layer and DFN jointly using $Y$
\State Obtain class probabilities and predicted labels $\widehat{Y}$

\Statex \quad \textit{Feature attribution (after training)}
\State Compute $IF_r=IF_{r,\mathrm{out}}+IF_{r,\mathrm{in}}-|(W_G)_{rr}|$
\State Assign zero importance to omitted aligned features
\For{$k\in\{1,3\}$}
    \State Back-attribute: $IF_k^{\mathrm{orig}}=Q_{k2}IF_k^{\mathrm{OT}}$
\EndFor
\State Retain reference importance: $IF_2^{\mathrm{orig}}=IF_2$
\State \Return $\widehat{Y}$ and $\{IF_k^{\mathrm{orig}}\}_{k=1}^{3}$
\end{algorithmic}
\end{algorithm}

\subsection{Optimal Transport-Based Multimodal Alignment}

\subsubsection{Optimal Transport and Feature Distributions}

Optimal transport provides a framework for comparing probability distributions by minimizing the cost of transporting probability mass between them \cite{Peyre2019OT}. In the classical Monge formulation, given probability measures $\mu$ and $\nu$ on Polish spaces (separable and complete metric spaces) $\mathcal{X}$ and $\mathcal{Y}$, respectively, a measurable map $T:\mathcal{X}\rightarrow\mathcal{Y}$ pushes $\mu$ forward to $\nu$ if
\begin{equation*}
T_{\#}\mu=\nu,\qquad (T_{\#}\mu)(B)=\mu\!\left(T^{-1}(B)\right)
\end{equation*}
for every Borel measurable set $B\subseteq\mathcal{Y}$. The Kantorovich formulation generalizes this deterministic mapping by allowing probability mass to be split among destinations and optimizing over couplings of the two measures. See \cite{figalli2021invitation} for further details.

In this study, we adopt the discrete Kantorovich formulation and define probability measures over features rather than samples. Because the samples are matched across modalities, each feature can be represented by its profile across the same $n$ samples:
\begin{equation*}
\begin{aligned}
\mathbf{x}_i^{(k)}&=X_k[:,i]\in\mathbb{R}^{n},\qquad i=1,\ldots,p_k,\quad k\in\{1,3\}, \\
\mathbf{x}_j^{(2)}&=X_2[:,j]\in\mathbb{R}^{n},\qquad j=1,\ldots,p_2.
\end{aligned}
\end{equation*}
The discrete feature distributions are
\begin{equation*}
\mu_1=\sum_{i=1}^{p_1}a_i\delta_{\mathbf{x}_i^{(1)}},\quad \nu=\sum_{j=1}^{p_2}b_j\delta_{\mathbf{x}_j^{(2)}},\quad \mu_3=\sum_{i=1}^{p_3}c_i\delta_{\mathbf{x}_i^{(3)}}, 
\end{equation*}
Here, $\delta_{\mathbf{x}}$ denotes the Dirac measure at $\mathbf{x}$, and $\mathbf{a}\in\Delta_{p_1}$, $\mathbf{b}\in\Delta_{p_2}$, and $\mathbf{c}\in\Delta_{p_3}$ are the corresponding feature-mass vectors, where
\begin{equation*}
\Delta_p=\left\{\mathbf{w}\in\mathbb{R}_+^p:\mathbf{w}^{\top}\mathbf{1}_p=1\right\}
\end{equation*}
denotes the probability simplex, $\mathbb{R}_+$ denotes the nonnegative real numbers, and $\mathbf{1}_p$ is the $p$-dimensional vector of ones. In our setting, we assign uniform masses within each modality:
\begin{equation*}
a_i=\frac{1}{p_1},\quad b_j=\frac{1}{p_2},\quad c_i=\frac{1}{p_3}.
\end{equation*}

\subsubsection{Feature-Level Transport Cost}

To compare the source and reference feature distributions, we define a ground-cost matrix $C_{k2}\in\mathbb{R}^{p_k\times p_2}$ for each non-reference modality $k\in\{1,3\}$, with rows indexed by source features and columns indexed by reference features. Assuming that the feature profiles used in the cost calculation are nonzero, the $(i,j)$th entry is defined by absolute cosine dissimilarity:
\begin{align*}
(C_{k2})_{ij}
&=1-\left|\cos\!\left(\mathbf{x}_i^{(k)},\mathbf{x}_j^{(2)}\right)\right|\\
&=1-\left|\frac{\left(\mathbf{x}_i^{(k)}\right)^{\top}\mathbf{x}_j^{(2)}}{\left\|\mathbf{x}_i^{(k)}\right\|_2\left\|\mathbf{x}_j^{(2)}\right\|_2}\right|, 
\end{align*}
where $i=1,\ldots,p_k$ and $j=1,\ldots,p_2$. Thus, $C_{12}\in\mathbb{R}^{p_1\times p_2}$, $C_{32}\in\mathbb{R}^{p_3\times p_2}$, and $0\leq(C_{k2})_{ij}\leq1$. Smaller costs indicate greater absolute cosine similarity between feature profiles.

This cost depends on the orientation of the feature profiles and is invariant to nonzero rescaling of either profile, which is useful when modalities have different measurement scales. Taking the absolute value makes the cost depend on the magnitude rather than the sign of cosine similarity. For nonnegative feature profiles, as in the min--max normalized data considered here, it coincides with ordinary cosine dissimilarity. The sensitivity analysis in Table~\ref{tab:transport_sensitivity} supports this choice as the default transport cost.

\subsubsection{Entropy-Regularized Optimal Transport}

Given the feature distributions and ground-cost matrices, we estimate a transport plan for each non-reference modality. A transport plan is a nonnegative matrix describing a joint allocation of probability mass across source and reference features \cite{Peyre2019OT}. For $X_1$ and $X_2$,
\begin{equation*}
\Pi(\mathbf{a},\mathbf{b})=\left\{T\in\mathbb{R}_+^{p_1\times p_2}:T\mathbf{1}_{p_2}=\mathbf{a},\;T^{\top}\mathbf{1}_{p_1}=\mathbf{b}\right\}.
\end{equation*}
Similarly, for $X_3$ and $X_2$,
\begin{equation*}
\Pi(\mathbf{c},\mathbf{b})=\left\{T\in\mathbb{R}_+^{p_3\times p_2}:T\mathbf{1}_{p_2}=\mathbf{c},\;T^{\top}\mathbf{1}_{p_3}=\mathbf{b}\right\}.
\end{equation*}
The marginal constraints ensure that the row sums equal the source feature masses and the column sums equal the reference feature masses.

The entropy-regularized plans are computed using Sinkhorn scaling \cite{Cuturi2013Sinkhorn,Peyre2019OT} and solve
\begin{equation*}
T_{12}^{*}=\arg\min_{T\in\Pi(\mathbf{a},\mathbf{b})}\left\{\langle T,C_{12}\rangle_F+\gamma\sum_{i=1}^{p_1}\sum_{j=1}^{p_2}T_{ij}\log T_{ij}\right\},
\end{equation*}
and
\begin{equation*}
T_{32}^{*}=\arg\min_{T\in\Pi(\mathbf{c},\mathbf{b})}\left\{\langle T,C_{32}\rangle_F+\gamma\sum_{i=1}^{p_3}\sum_{j=1}^{p_2}T_{ij}\log T_{ij}\right\},
\end{equation*}
where $\langle T,C\rangle_F=\operatorname{tr}(T^{\top}C)=\sum_{i,j}T_{ij}C_{ij}$ denotes the Frobenius inner product, and $\gamma>0$ is the entropy
regularization parameter. We adopt the convention $0\log 0=0$. Equivalently, with
\begin{equation*}
H(T)=-\sum_{i,j}T_{ij}\log T_{ij},
\end{equation*}
the objective is $\langle T,C\rangle_F-\gamma H(T)$. The transport-cost term favors similar feature profiles, whereas the entropy term favors more diffuse couplings. The parameter $\gamma$ controls the balance between transport cost and entropy: smaller values place greater emphasis on the ground-cost structure, whereas larger values favor higher-entropy couplings. As $\gamma\rightarrow0^+$, the entropy contribution vanishes, and the regularized problem approaches the corresponding unregularized OT problem \cite{Peyre2019OT}. The sensitivity analysis in Table~\ref{tab:transport_sensitivity} supports $\gamma=0.05$ as the default entropy regularization parameter.


\subsubsection{Transport to the Reference Feature Space}

The estimated transport plans describe weighted correspondences between source and reference features. To construct aligned representations, we divide the transport weights associated with each reference feature by its target mass. Assume $b_j>0$ for every reference feature, as ensured by the uniform masses used here, and let

\begin{equation*}
D_{\mathbf{b}}=\operatorname{diag}(\mathbf{b})\in\mathbb{R}^{p_2\times p_2}.
\end{equation*}
Define the normalized transport plan
\begin{equation*}
Q_{k2}=T_{k2}^{*}D_{\mathbf{b}}^{-1}\in\mathbb{R}^{p_k\times p_2},\qquad k\in\{1,3\}.
\end{equation*}
The aligned representation of modality $k$ is
\begin{equation}
\widetilde{X}_k=X_kQ_{k2}=X_kT_{k2}^{*}D_{\mathbf{b}}^{-1}\in\mathbb{R}^{n\times p_2}. \label{eq:aligned-representation}
\end{equation}
Under uniform target masses, $D_{\mathbf{b}}^{-1}=p_2I_{p_2}$, so
\begin{equation}
Q_{k2}=p_2T_{k2}^{*},\quad \widetilde{X}_k=p_2X_kT_{k2}^{*}.\label{eq:uniform-aligned-representation}
\end{equation}

\subsubsection{Properties of the OT-Aligned Representation}

The representation in Equation~\eqref{eq:aligned-representation} has several mathematical properties determined by the nonnegativity and marginal constraints of the transport plans. These properties characterize the alignment itself and do not depend on the subsequent feature graph or prediction model.

\begin{proposition}[Convex combination]\label{proposition:convex-combination}
For any source modality $k\in\{1,3\}$ and reference feature $j=1,\ldots,p_2$, the aligned feature profile $\widetilde{X}_k[:,j]$ is a convex combination of source feature profiles $X_k[:,i]$, $i=1,\ldots,p_k$, with weights given by the $j$-th column of $Q_{k2}$:
\begin{equation*}
\widetilde{X}_k[:,j]=\sum_{i=1}^{p_k}(Q_{k2})_{ij}X_k[:,i].
\end{equation*}
\end{proposition}

\begin{proof}
By Equation~\eqref{eq:aligned-representation}, $\widetilde{X}_k=X_kQ_{k2}$, which gives the stated representation.
Since $b_j>0$, the nonnegativity and target marginal constraint of $T_{k2}^{*}$ imply
\begin{equation*}
(Q_{k2})_{ij}\geq0,\qquad \sum_{i=1}^{p_k}(Q_{k2})_{ij}=\frac{1}{b_j}\sum_{i=1}^{p_k}(T_{k2}^{*})_{ij}=1.
\end{equation*}
Thus, each aligned feature profile is a weighted average of the source feature profiles.
\end{proof}

\begin{corollary}[Range preservation]
If $L_k\leq(X_k)_{si}\leq U_k$ for all samples $s$ and source features $i$, then
\begin{equation*}
L_k\leq(\widetilde{X}_k)_{sj}\leq U_k
\end{equation*}
for all samples $s$ and aligned features $j$. In particular, if the
entries of $X_k$ lie in $[0,1]$, alignment preserves the bounds $[0,1]$.
\end{corollary}

\begin{proof}
By Proposition~\ref{proposition:convex-combination}, \begin{equation}
(\widetilde{X}_k)_{sj}
=
\sum_{i=1}^{p_k}
(Q_{k2})_{ij}(X_k)_{si} = \frac{1}{b_j}\sum_{i=1}^{p_k}(T_{k2}^{*})_{ij} (X_k)_{si}. \label{eq:rangePreservation}
\end{equation} 
Since $(\widetilde{X}_k)_{sj}$ is a convex combination of values in $[L_k,U_k]$, it also lies in the same interval.
\end{proof}

\begin{proposition}[Sample-wise mean preservation]\label{proposition:meanpreservation}
Under uniform source and target feature masses, OT alignment preserves the mean across features for every sample:
\begin{equation*}
\frac{1}{p_2}\widetilde{X}_k\mathbf{1}_{p_2}=\frac{1}{p_k}X_k\mathbf{1}_{p_k},\qquad k\in\{1,3\}.
\end{equation*}
Consequently, the overall mean of each source modality is also preserved.
\end{proposition}

\begin{proof}
Using $\widetilde{X}_k=p_2X_kT_{k2}^{*}$ from Equation~\eqref{eq:uniform-aligned-representation} and the source marginal constraint $T_{k2}^{*}\mathbf{1}_{p_2}=p_k^{-1}\mathbf{1}_{p_k}$,
\begin{equation*}
\frac{1}{p_2}\widetilde{X}_k\mathbf{1}_{p_2}=X_kT_{k2}^{*}\mathbf{1}_{p_2}=\frac{1}{p_k}X_k\mathbf{1}_{p_k}.
\end{equation*}
Thus, for each sample $s$,
\begin{equation}\label{eq:samplewise_mean}
\bar{x}_{ks}:=\frac{1}{p_k}\sum_{i=1}^{p_k}(X_k)_{si}=\frac{1}{p_2}\sum_{j=1}^{p_2}(\widetilde{X}_k)_{sj}=:\bar{\widetilde{x}}_{ks}.
\end{equation}
Averaging this equality over the $n$ samples establishes preservation of the overall mean.
\end{proof}

\begin{proposition}[Contraction under convex functions]\label{proposition:contraction}
Under uniform source and target feature masses, for any source modality $k\in\{1,3\}$, sample $s$, and convex function $\phi:\mathbb{R}\rightarrow\mathbb{R}$,
\begin{equation*}
\frac{1}{p_2}\sum_{j=1}^{p_2}\phi\!\left((\widetilde{X}_k)_{sj}\right)\leq\frac{1}{p_k}\sum_{i=1}^{p_k}\phi\!\left((X_k)_{si}\right).
\end{equation*}
\end{proposition}

\begin{proof}
Since each column of $Q_{k2}$ is nonnegative and sums to one, by Equation~\eqref{eq:rangePreservation}, Jensen's inequality gives
\begin{equation*}
\phi\!\left((\widetilde{X}_k)_{sj}\right)\leq\sum_{i=1}^{p_k}(Q_{k2})_{ij}\phi\!\left((X_k)_{si}\right).
\end{equation*}
Moreover, the uniform marginals imply
\begin{equation*}
\frac{1}{p_2}\sum_{j=1}^{p_2}(Q_{k2})_{ij}=\sum_{j=1}^{p_2}(T_{k2}^{*})_{ij}=\frac{1}{p_k}.
\end{equation*}
Averaging over the $p_2$ aligned features and applying the uniform marginal constraints yields
\begin{align*}
\frac{1}{p_2}\sum_{j=1}^{p_2}\phi\!\left((\widetilde{X}_k)_{sj}\right)
&\leq
\sum_{i=1}^{p_k}\left[\frac{1}{p_2}\sum_{j=1}^{p_2}(Q_{k2})_{ij}\right]\phi\!\left((X_k)_{si}\right)\\
&=\frac{1}{p_k}\sum_{i=1}^{p_k}\phi\!\left((X_k)_{si}\right),
\end{align*}
which proves the result.
\end{proof}

\begin{corollary}[Contraction of variance across features]
Under uniform source and target feature masses, for any source modality $k\in\{1,3\}$ and sample $s$, OT alignment does not increase the variance across features:
\begin{equation*}
\frac{1}{p_2}\sum_{j=1}^{p_2}\left[(\widetilde{X}_k)_{sj}-\bar{\widetilde{x}}_{ks}\right]^2
\leq
\frac{1}{p_k}\sum_{i=1}^{p_k}\left[(X_k)_{si}-\bar{x}_{ks}\right]^2,
\end{equation*}
where $\bar{x}_{ks}$ and $\bar{\widetilde{x}}_{ks}$ are the source and aligned feature means defined in Equation~\eqref{eq:samplewise_mean}. Equality holds if and only if $(X_k)_{si}=(\widetilde{X}_k)_{sj}$ for every pair $(i,j)$ such that $(T_{k2}^{*})_{ij}>0$. In particular, if the transport plan is strictly positive, equality holds if and only if the source feature values are constant across features for sample $s$.
\end{corollary}

\begin{proof}
By Proposition~\ref{proposition:meanpreservation}, $\bar{x}_{ks}=\bar{\widetilde{x}}_{ks}$. The contraction inequality therefore follows directly from Proposition~\ref{proposition:contraction} by taking $\phi(u)=(u-\bar{x}_{ks})^2$.

To characterize the equality condition, we use the uniform marginal constraints and the identity $\widetilde{X}_k=p_2X_kT_{k2}^{*}$ to express the reduction in variance as
\begin{align*}
&\frac{1}{p_k}\sum_{i=1}^{p_k}\left[(X_k)_{si}-\bar{x}_{ks}\right]^2
-\frac{1}{p_2}\sum_{j=1}^{p_2}\left[(\widetilde{X}_k)_{sj}-\bar{\widetilde{x}}_{ks}\right]^2\\
&=\sum_{i=1}^{p_k}\sum_{j=1}^{p_2}(T_{k2}^{*})_{ij}\left[(X_k)_{si}-(\widetilde{X}_k)_{sj}\right]^2.
\end{align*}
The right-hand side is a nonnegative, transport-weighted sum of squared differences between the source and aligned feature values. It is zero if and only if $(X_k)_{si}=(\widetilde{X}_k)_{sj}$ whenever $(T_{k2}^{*})_{ij}>0$.

If the transport plan is strictly positive, this condition requires all source and aligned feature values for sample $s$ to be identical. Conversely, if the source feature values are constant, Proposition~\ref{proposition:convex-combination} ensures that all aligned feature values equal the same constant. This establishes the stated equality conditions.
\end{proof}

Together, these results characterize the averaging induced by OT alignment. Each aligned feature profile is a convex combination of the source feature profiles, while uniform feature masses ensure sample-wise mean preservation and contraction of dispersion across features. The exact variance reduction further quantifies the averaging effect through a transport-weighted sum of squared differences between source and aligned feature values.

\subsubsection{OT-Aligned Multimodal Representation}

Although the modalities may have different numbers and types of features, alignment produces representations with a common feature dimension:
\begin{equation*}
\widetilde{X}_1,\;X_2,\;\widetilde{X}_3\in\mathbb{R}^{n\times p_2}.
\end{equation*}
Under uniform feature masses, the combined representation is
\begin{align*}
X_{\mathrm{OT}}&=\left[\widetilde{X}_1,X_2,\widetilde{X}_3\right]=\left[p_2X_1T_{12}^{*},X_2,p_2X_3T_{32}^{*}\right]\in\mathbb{R}^{n\times3p_2}.
\end{align*}

This construction retains the original reference modality and represents each non-reference modality using the same reference feature index. The three blocks remain separate within $X_{\mathrm{OT}}$, preserving their modality-specific contributions. We next use this combined representation to construct a joint supervised feature graph.

\subsection{Joint Directed Weighted Feature Graph Construction}

\textit{Graph notation.} Let $G=(V,E)$ denote a directed weighted graph, where $V=\{v_1,\ldots,v_p\}$ is the set of vertices and $E\subseteq V\times V$ is the set of directed edges. The graph is represented by a weighted adjacency matrix $A\in\mathbb{R}_+^{p\times p}$, where $A_{ru}>0$ indicates a directed edge from vertex $v_r$ to vertex $v_u$, with its magnitude representing the corresponding edge weight, and $A_{ru}=0$ indicates the absence of such an edge. Since the graph is directed, $A$ is not necessarily symmetric. In our framework, graph vertices correspond to features rather than samples.

Given the combined representation $X_{\mathrm{OT}}$, we use XGBoost \cite{Chen2016XGBoost} to select informative features and construct a joint response-informed feature graph. The boosting procedure generates a collection of decision trees, with later trees improving the predictive objective of the current ensemble. The resulting tree structures provide ordered feature relationships for graph-embedded feature learning. Specifically, an ensemble of $M$ boosted trees is fitted using $X_{\mathrm{OT}}$ as the predictor matrix and $Y$ as the response. For the $m$-th tree, let $G_m=(V^m,E^m)$ denote its corresponding feature graph. A directed edge $a\rightarrow b$ is included when feature $a$ occurs before feature $b$ along the same root-to-leaf path. The direction therefore records the ordering of the two features in the fitted tree: after a split based on feature $a$, feature $b$ is subsequently used to further partition observations within one of the resulting subsets. These directed relationships are predictive rather than causal and should not be interpreted as causal effects among the underlying variables.

The feature relationships are aggregated over the $M$ trees to construct a joint directed weighted feature graph
\begin{equation*}
G^*=(V^*,E^*),
\qquad
V^*=\bigcup_{m=1}^{M}V^m,
\qquad
E^*=\bigcup_{m=1}^{M}E^m.
\end{equation*}
For each directed edge in $E^*$, its weight is defined by its frequency of occurrence across the tree ensemble. Thus, repeatedly occurring ordered feature pairs receive larger edge weights. Features that do not appear in the fitted trees are excluded from $V^*$. 
Let $p^*=|V^*|$ denote the number of retained feature nodes, and let
\begin{equation*}
X_{\mathrm{OT}}^*
\in\mathbb{R}^{n\times p^*}
\end{equation*}
denote the reduced predictor matrix consisting of the $p^*$ features retained in the XGBoost-generated graph, ordered consistently with the vertices of $G^*$. Let $A\in\mathbb{R}_+^{p^*\times p^*}$ denote the corresponding directed weighted adjacency matrix.

Because XGBoost is fitted to the combined OT-aligned representation, the nodes in $G^*$ may correspond to features from any of the three modalities. Consequently, the resulting graph can represent predictive relationships both within and across modalities. This construction provides a sparse, response-informed feature graph that is subsequently incorporated into the graph-embedded feature learning module.

\subsection{Graph-Embedded Feature Learning}

Motivated by the Graph-Embedded Deep Feedforward Network (GEDFN) framework \cite{Kong2018GEDFN} and its extension to directed weighted graphs \cite{Yang2026TFDWGNet}, we incorporate the XGBoost-generated feature graph into the first neural network layer to learn a graph-embedded feature representation. Rather than treating the retained predictors as fully connected at the input layer, we use the graph structure to constrain and weight the connections between the input features and their hidden representations.

\subsubsection{Adjacency matrix normalization.} Given the directed weighted adjacency matrix $A\in\mathbb{R}_+^{p^*\times p^*}$, self-loops are added to retain each feature's own contribution:
\begin{equation*}
\widetilde{A}=A+I_{p^*},
\end{equation*}
where $I_{p^*}$ denotes the identity matrix of dimension $p^*$. Let $\widetilde{D}$ denote the diagonal degree matrix associated with $\widetilde{A}$, with
\begin{equation*}
\widetilde{D}_{rr}=\sum_{u=1}^{p^*}\widetilde{A}_{ru},
\qquad r=1,\ldots,p^*.
\end{equation*}
We define the normalized directed weighted adjacency matrix as
\begin{equation}
\widetilde{A}_{\mathrm{norm}}
=\widetilde{D}^{-1/2}
\widetilde{A}
\widetilde{D}^{-1/2}.
\label{eq:normalized_adjacency}
\end{equation}
Accordingly,
\begin{equation*}
(\widetilde{A}_{\mathrm{norm}})_{ru}
=\frac{\widetilde{A}_{ru}}
{\sqrt{\widetilde{D}_{rr}\widetilde{D}_{uu}}}.
\end{equation*}
Because multiplication by the positive diagonal degree factors does not alter the zero pattern or direction of the adjacency matrix, $\widetilde{A}_{\mathrm{norm}}$ preserves the directed structure of $\widetilde{A}$ while rescaling its edge weights according to node connectivity.

\subsubsection{Graph-embedded neural layer.} Let $W_{\mathrm{in}}\in\mathbb{R}^{p^*\times p^*}$ denote the trainable weight matrix connecting the input layer to the first hidden layer. We define the effective graph-constrained weight matrix as
\begin{equation}
W_G=W_{\mathrm{in}}\odot\widetilde{A}_{\mathrm{norm}},
\label{eq:graph_weight}
\end{equation}
where $\odot$ denotes the Hadamard product. Thus,
\begin{equation*}
(W_G)_{ru}
=(W_{\mathrm{in}})_{ru}
\frac{\widetilde{A}_{ru}}
{\sqrt{\widetilde{D}_{rr}\widetilde{D}_{uu}}}.
\end{equation*}
In particular, if $\widetilde{A}_{ru}=0$, then $(W_G)_{ru}=0$ regardless of the value of $(W_{\mathrm{in}})_{ru}$. Therefore, the estimated graph restricts the first-layer parameterization to graph-supported connections, while its normalized edge weights modulate the corresponding trainable connections.

The graph-embedded feature representation is defined as
\begin{equation}
H_1=\sigma\left(X_{\mathrm{OT}}^*W_G+b_{\mathrm{in}}\right),
\label{eq:graph_hidden_layer}
\end{equation}
where $b_{\mathrm{in}}$ is the bias vector and $\sigma(\cdot)$ denotes the activation function. In this study, the ReLU activation function is used. Since $W_G\in\mathbb{R}^{p^*\times p^*}$, the resulting representation $H_1\in\mathbb{R}^{n\times p^*}$ retains a one-to-one correspondence between its hidden units and the $p^*$ retained feature nodes. This graph-embedded layer learns nonlinear feature representations by incorporating the directed weighted relationships within and across modalities. The resulting representation serves as the input to the residual deep feedforward network for final prediction. The graph-constrained weight matrix also provides the basis for subsequent feature attribution.

\subsection{Residual Deep Feedforward Network for Prediction}

The graph-embedded feature representation $H_1$ is passed to a deep feedforward network (DFN) with residual connections for final prediction. The residual architecture combines nonlinear feature transformations with skip connections, facilitating the optimization of a deeper prediction model \cite{chen2020deep}. Depending on whether the input and output dimensions agree, we use either an identity block or a projection block.

For an identity block, the input and output dimensions are the same. Let $H_{\mathrm{in}}$ denote the input to a residual block. Omitting bias terms for notational simplicity, the block output is
\begin{equation*}
H_{\mathrm{out}}
=\sigma\left[
\sigma\left\{
\sigma(H_{\mathrm{in}}W_1)W_2
\right\}W_3+H_{\mathrm{in}}
\right],
\end{equation*}
where $W_1$, $W_2$, and $W_3$ are trainable weight matrices. When the input and output dimensions differ, a projection matrix $W_p$ is applied to the skip connection:
\begin{equation*}
H_{\mathrm{out}}
=\sigma\left[
\sigma\left\{
\sigma(H_{\mathrm{in}}W_1)W_2
\right\}W_3+H_{\mathrm{in}}W_p
\right].
\end{equation*}
In our setting, the hidden width is fixed after the initial transformation. Therefore, a projection is required only when the representation entering the residual network differs from the specified hidden width, while subsequent residual blocks use identity connections.

The final DFN representation is passed to an output layer for multiclass classification. Let $z_{s,c}$ denote the output logit for sample $s$ and class $c$. The estimated class probability is obtained using the softmax function:
\begin{equation*}
\widehat{y}_{s,c}
=\frac{\exp(z_{s,c})}
{\sum_{\ell=1}^{C}\exp(z_{s,\ell})},
\qquad c=1,\ldots,C.
\end{equation*}
The predicted class is
\begin{equation*}
\widehat{y}_s=\arg\max_{c\in\{1,\ldots,C\}}\widehat{y}_{s,c}.
\end{equation*}

The graph-embedded layer and residual DFN are trained jointly, allowing the learned feature representation to adapt to the prediction objective while respecting the graph-constrained connections in the first layer. Details of network training and hyperparameter selection are provided in Section~3.

\subsection{Model Interpretability}

OT-FGNet provides feature-level interpretation by combining the learned graph-constrained network parameters with the OT mappings. Feature importance is first evaluated using the trained graph-embedded layer and subsequently mapped back to the original feature spaces. This procedure connects the learned feature relationships to the original measured variables despite the heterogeneous feature spaces across modalities.

\subsubsection{Graph-Based Feature Importance}

Feature importance is first evaluated in the OT-aligned feature space using the effective graph-constrained weight matrix $W_G$ defined in Equation~\eqref{eq:graph_weight}. Building upon connection weight-based importance measures \cite{Kong2018GEDFN, olden2002illuminating, Kong2020ForgeNet}, we account for both the outgoing and incoming roles of each feature in the directed weighted feature graph. Since $W_G$ incorporates both the trainable network weights and the normalized graph weights, the resulting importance measure reflects the effective graph-constrained connections learned in the graph-embedded layer.

For a retained feature node $r$, its outgoing connection importance is defined as
\begin{equation}
IF_{r,\mathrm{out}}
=\sum_{u=1}^{p^*}\left|(W_G)_{ru}\right|
=\sum_{u=1}^{p^*}
\left|
(W_{\mathrm{in}})_{ru}
(\widetilde{A}_{\mathrm{norm}})_{ru}
\right|,
\label{eq:outgoing_importance}
\end{equation}
whereas its incoming connection importance is defined as
\begin{equation}
IF_{r,\mathrm{in}}
=\sum_{u=1}^{p^*}\left|(W_G)_{ur}\right|
=\sum_{u=1}^{p^*}
\left|
(W_{\mathrm{in}})_{ur}
(\widetilde{A}_{\mathrm{norm}})_{ur}
\right|.
\label{eq:incoming_importance}
\end{equation}
The outgoing component summarizes the magnitudes of the effective connections from input feature $r$ to the hidden units associated with the graph nodes, whereas the incoming component summarizes the magnitudes of the effective connections from the input features to the hidden unit associated with feature $r$.

Because $\widetilde{A}$ contains self-loops, the diagonal connection $(W_G)_{rr}$ is included in both $IF_{r,\mathrm{out}}$ and $IF_{r,\mathrm{in}}$. To account for both the outgoing and incoming roles of feature $r$ while counting its self-connection only once, its overall importance is defined as
\begin{equation}
IF_r=IF_{r,\mathrm{out}}
+IF_{r,\mathrm{in}}
-\left|(W_G)_{rr}\right|,
\qquad r=1,\ldots,p^*.
\label{eq:feature_importance}
\end{equation}
Equivalently,
\begin{equation*}
IF_r=
\sum_{u=1}^{p^*}\left|(W_G)_{ru}\right|
+\sum_{u=1}^{p^*}\left|(W_G)_{ur}\right|
-\left|(W_G)_{rr}\right|.
\end{equation*}
Thus, $IF_r$ summarizes the aggregate magnitude of the effective graph-constrained connections associated with feature $r$.

Features not retained in the XGBoost-generated graph are assigned an importance score of zero, thereby restoring the importance scores to the full aligned input space $[\widetilde{X}_1,X_2,\widetilde{X}_3]$. Let $IF_1^{\mathrm{OT}}\in\mathbb{R}_+^{p_2}$, $IF_2\in\mathbb{R}_+^{p_2}$, and $IF_3^{\mathrm{OT}}\in\mathbb{R}_+^{p_2}$ denote the resulting feature importance vectors for the three modalities, respectively.

\subsubsection{OT-Based Back-Attribution to Original Features}

The resulting importance scores for the non-reference modalities correspond to OT-aligned features rather than the original features. To express these scores in the original modality-specific feature spaces, we map aligned-feature importance back through the same normalized transport plans used to construct the aligned representations.

For $k\in\{1,3\}$, recall from Proposition~\ref{proposition:convex-combination} that
\begin{equation*}
\widetilde{X}_k[:,j]
=\sum_{i=1}^{p_k}(Q_{k2})_{ij}X_k[:,i],
\end{equation*}
with $(Q_{k2})_{ij}\geq0$ and $\sum_{i=1}^{p_k}(Q_{k2})_{ij}=1$. These normalized transport weights provide a natural allocation rule for distributing the importance of each aligned feature among its contributing source features. Specifically, we allocate the importance score $IF_{k,j}^{\mathrm{OT}}$ of aligned feature $j$ to original feature $i$ in proportion to $(Q_{k2})_{ij}$. Summing over all aligned features gives
\begin{equation*}
IF_{k,i}^{\mathrm{orig}}
=\sum_{j=1}^{p_2}(Q_{k2})_{ij}IF_{k,j}^{\mathrm{OT}},
\qquad i=1,\ldots,p_k,
\end{equation*}
or, equivalently,
\begin{equation}
IF_k^{\mathrm{orig}}=Q_{k2}IF_k^{\mathrm{OT}},
\qquad k\in\{1,3\}.
\end{equation}
Under uniform target masses, $Q_{k2}=p_2T_{k2}^{*}$, and hence
\begin{equation*}
IF_k^{\mathrm{orig}}
=p_2T_{k2}^{*}IF_k^{\mathrm{OT}}.
\end{equation*}
The reference modality is not transported, so $IF_2^{\mathrm{orig}}=IF_2$.

\begin{corollary}[Importance conservation under OT back-attribution]
For each non-reference modality $k\in\{1,3\}$, the OT-based back-attribution preserves the total feature importance:
\begin{equation*}
\sum_{i=1}^{p_k}IF_{k,i}^{\mathrm{orig}}
=\sum_{j=1}^{p_2}IF_{k,j}^{\mathrm{OT}}.
\end{equation*}
\end{corollary}

\begin{proof}
By the target marginal constraint, each column of $Q_{k2}$ sums to one. Therefore,
\begin{align*}
\sum_{i=1}^{p_k}IF_{k,i}^{\mathrm{orig}}
&=\sum_{j=1}^{p_2}
\left(\sum_{i=1}^{p_k}(Q_{k2})_{ij}\right)
IF_{k,j}^{\mathrm{OT}}\\
&=\sum_{j=1}^{p_2}IF_{k,j}^{\mathrm{OT}}.
\end{align*}
\end{proof}

This allocation preserves the total importance assigned to each modality and connects importance in the aligned representation to the original measured features. Conservation follows from the target marginal constraints and does not require uniform source masses. The resulting scores characterize the allocation of graph-based connection importance through the fitted transport representation and provide modality-specific rankings of the original features. These scores characterize model-based connection importance rather than causal effects or direct contributions to individual predictions.

\begin{table*}[htbp]
\caption{Characteristics of the BRCA, UCEC, and KIPAN datasets used to evaluate OT-FGNet. The sample size ($n$), number of classes ($C$), and class distributions are reported for each dataset. Arrows indicate feature dimensions before and after preprocessing. BRCA = Breast Carcinoma; UCEC = Uterine Corpus Endometrial Carcinoma; KIPAN = TCGA Pan-Kidney cohort.}
\label{tab:datainfo}
\centering
\setlength{\tabcolsep}{4pt}
\renewcommand{\arraystretch}{1.05}
\begin{tabular}{@{}lcclccc@{}}
\toprule
& & & & \multicolumn{3}{c}{\textbf{Feature dimensions (original $\rightarrow$ preprocessed)}} \\
\cmidrule(lr){5-7}
\textbf{Dataset} & $\boldsymbol{n}$ & $\boldsymbol{C}$ & \textbf{Class distribution} & \textbf{Methylation} & \textbf{mRNA} & \textbf{miRNA} \\
\midrule
BRCA & 875 & 5 & Normal-like (115), Basal-like (131), HER2-enriched (46)
& $20{,}531 \rightarrow 1{,}000$
& $20{,}106 \rightarrow 1{,}000$
& $503 \rightarrow 503$ \\
& & & Luminal A (436), Luminal B (147) & & & \\
\addlinespace
UCEC & 430 & 3 & EEA (311), SEA (98), MSEAC (21)
& $20{,}118 \rightarrow 2{,}000$
& $20{,}531 \rightarrow 2{,}000$
& $554 \rightarrow 554$ \\
\addlinespace
KIPAN & 707 & 3 & KICH (66), KIRC (343), KIRP (298)
& $20{,}531 \rightarrow 2{,}000$
& $20{,}111 \rightarrow 2{,}000$
& $472 \rightarrow 472$ \\
\bottomrule
\end{tabular}
\end{table*}

\begin{table}[htbp]
\caption{Hyperparameter search ranges and evaluated transport configurations for OT-FGNet on BRCA, UCEC, and KIPAN. Selected settings are highlighted in bold.}
\label{tab:hyperparams}
\centering
\setlength{\tabcolsep}{4pt}
\renewcommand{\arraystretch}{1.05}
\begin{tabular}{@{}lr@{}}
\toprule
\textbf{Hyperparameter} & \textbf{Candidate Settings} \\
\midrule
\multicolumn{2}{l}{\textit{OT-based feature alignment}} \\
Transport cost & \textbf{Abs-cosine}, Correlation, RMSE \\
Transport algorithm & \textbf{Sinkhorn}, EMD \\
Entropy regularization ($\gamma$) & 0.001, 0.01, \textbf{0.05}, 0.1, 0.5, 1 \\
\addlinespace
\multicolumn{2}{l}{\textit{Joint feature graph construction}} \\
Number of XGBoost trees ($M$) & 50, \textbf{100}, 200, 500, 1000 \\
\addlinespace
\multicolumn{2}{l}{\textit{Graph-embedded architecture}} \\
Number of hidden layers & \textbf{1}, 2, 3 \\
Layer width & Fixed to $p^*$ \\
Activation function & \textbf{ReLU}, LeakyReLU \\
\addlinespace
\multicolumn{2}{l}{\textit{Residual prediction network}} \\
Number of residual blocks & 1, 2, \textbf{3}, 5 \\
Hidden layers per block & 1, 2, \textbf{3} \\
Layer width & 32, \textbf{64}, 128 \\
\addlinespace
\multicolumn{2}{l}{\textit{Network optimization}} \\
Learning rate & 0.001, 0.0005, \textbf{0.0001} \\
Batch size & 8, 16, 32, \textbf{64} \\
Maximum epochs & 500, \textbf{1000}, 1500 \\
\addlinespace
\multicolumn{2}{l}{\textit{Regularization and early stopping}} \\
Dropout rate & 0.2, 0.3, \textbf{0.5} \\
$L_2$ penalty ($\lambda$) & \textbf{0.01} \\
Early stopping patience & 5, \textbf{10} \\
Minimum improvement & \textbf{0.001}, 0.005 \\
\bottomrule
\end{tabular}
\end{table}

\section{Real Data Experiments}

\subsection{Data Overview}

We evaluate OT-FGNet using three multi-omics cancer datasets from The Cancer Genome Atlas (TCGA): breast carcinoma (BRCA), uterine corpus endometrial carcinoma (UCEC), and the pan-kidney cohort (KIPAN). Each dataset contains DNA methylation, messenger RNA (mRNA) expression, and microRNA (miRNA) expression measured on matched patients. Only subjects with measurements available in all three modalities are included. The UCEC and KIPAN data were obtained through the Broad GDAC Firehose resource, with preprocessing following \cite{Lu2023DynamicLearning}. Table~\ref{tab:datainfo} summarizes the sample sizes, class distributions, and feature dimensions.

BRCA contains 875 patients in five PAM50 classes, while UCEC and KIPAN contain 430 and 707 patients, respectively, each with three classes. The retained methylation, mRNA, and miRNA dimensions are 1,000, 1,000, and 503 for BRCA; 2,000, 2,000, and 554 for UCEC; and 2,000, 2,000, and 472 for KIPAN. The data are min--max normalized before alignment. We use mRNA as the reference modality and align the other two modalities to its feature index. Before graph-based feature retention, the combined representations contain 3,000 predictors for BRCA and 6,000 for each of UCEC and KIPAN. The aligned coordinates represent mixtures of source variables and retain their source-modality identities.

The class distributions vary substantially across the datasets. The largest classes contain 436 of 875 patients in BRCA, 311 of 430 in UCEC, and 343 of 707 in KIPAN, accounting for 49.8\%, 72.3\%, and 48.5\% of the respective cohorts. The smallest classes contain 46, 21, and 66 patients. These differences motivate reporting class-balanced performance alongside overall classification accuracy. Together, these three datasets provide a diverse evaluation setting with varying classification complexity, class distributions, and feature dimensions.

\subsection{Implementation and Experimental Setting}

The OT plans are computed using the Python Optimal Transport (\texttt{POT}) library \cite{Flamary2021POT}. The directed weighted feature graph is constructed using the \texttt{xgboost} Python library, and the GEDFN and residual DFN are implemented in \texttt{TensorFlow}. For the OT alignment module, we adopt entropy-regularized optimal transport computed by the Sinkhorn algorithm, with absolute cosine dissimilarity as the transport cost and uniform feature masses for both source and reference modalities. The entropy regularization parameter is set to $\gamma=0.05$, as supported by the sensitivity analysis.

The neural network is trained using mini-batch optimization with the Adam optimizer \cite{Kingma2015Adam}. ReLU activation is used in the hidden layers, and softmax is applied in the output layer to estimate class probabilities. Let $y_{i,c}$ denote the indicator that sample $i$ belongs to class $c$, and let $\widehat{y}_{i,c}$ denote its estimated class probability. Model parameters are estimated by minimizing categorical cross-entropy with $L_2$ regularization on the trainable weights:
\begin{equation*}
\mathcal{L}_{\mathrm{total}}
=
-\frac{1}{n_{\mathrm{tr}}}
\sum_{i=1}^{n_{\mathrm{tr}}}
\sum_{c=1}^{C}
y_{i,c}\log(\widehat{y}_{i,c})
+
\lambda
\left(
\sum_{w\in\Theta_{\mathrm{GEDFN}}}w^2
+
\sum_{w\in\Theta_{\mathrm{DFN}}}w^2
\right),
\end{equation*}
where $n_{\mathrm{tr}}$ is the number of training samples, $C$ is the number of classes, $\Theta_{\mathrm{GEDFN}}$ and $\Theta_{\mathrm{DFN}}$ denote the sets of trainable weights in the GEDFN and residual DFN, respectively, and $\lambda$ is the regularization parameter.

Table~\ref{tab:hyperparams} summarizes the hyperparameter tuning ranges and evaluated transport configurations, with the settings adopted in the final model highlighted in bold. The selected architecture uses 100 XGBoost trees for joint feature graph construction, followed by one graph-embedded layer of width $p^*$ and three residual blocks, each containing three hidden layers of width 64. Neural network training uses a learning rate of 0.0001, a batch size of 64, and a maximum of 1{,}000 epochs. Dropout, batch normalization, $L_2$ regularization, and early stopping are employed to mitigate overfitting. The dropout rate and regularization parameter $\lambda$ are set to 0.5 and 0.01, respectively. Early stopping monitors the penalized validation loss with a minimum improvement of 0.001 and a patience of 10 validation checks.

For fair comparisons, all competing models are evaluated using the same data partitions and performance metrics as OT-FGNet, with their hyperparameters selected based on validation performance. Where applicable, the neural network models use consistent training and regularization settings. For the ablation study, the hyperparameter settings of OT-FGNet are retained whenever applicable, except for the component under investigation. Similarly, in the sensitivity analysis, only the transport cost, transport algorithm, or entropy regularization parameter is varied, while the remaining model settings are held fixed.

Predictive performance is evaluated over 20 independent repetitions of stratified training, validation, and test splits with proportions of 60\%, 20\%, and 20\%, respectively. Different random seeds are used across repetitions to account for variability arising from data partitioning and model training. OT alignment is performed at the cohort level using feature measurements from all subjects without access to response labels. Within each repetition, XGBoost-based feature selection and directed weighted graph construction are performed exclusively on the training data, and the resulting feature set and graph structure are held fixed for the validation and test samples. Neural network parameters are estimated using the training data, while hyperparameter selection and early stopping are guided by the validation data. Test response labels are reserved exclusively for predictive performance evaluation. All experiments are conducted on the Lemhi supercomputer \cite{lemhi2026}, with each computational job requesting four CPUs and 20~GB of memory.

\subsection{Model Evaluation and Comparison}

We evaluate OT-FGNet through three complementary analyses: (i) predictive performance comparisons with representative machine learning and deep learning methods, (ii) an ablation study examining the contributions of individual framework components, and (iii) a sensitivity analysis assessing the effects of entropy regularization and transport specification.

\begin{table*}[htbp]
\caption{Classification performance of OT-FGNet and six competing models on BRCA, UCEC, and KIPAN. Values are reported as mean $\pm$ standard deviation [nominal 95\% confidence interval for the mean] over 20 runs. Bold values indicate the results with the highest reported mean for each dataset and metric, including ties.}
\label{tab:classification}
\centering
\begin{tabular}{@{}lllll@{}}
\toprule
\textbf{Dataset} & \textbf{Model} & \textbf{Accuracy} & \textbf{F1-weighted} & \textbf{F1-macro} \\
\midrule
\multirow{7}{*}{BRCA} 
& RF & $0.747 \pm 0.026\ [0.735, 0.759]$ & $0.736 \pm 0.029\ [0.722, 0.750]$ & $0.671 \pm 0.036\ [0.654, 0.688]$ \\
& XGBoost & $0.742 \pm 0.021\ [0.732, 0.752]$ & $0.731 \pm 0.024\ [0.720, 0.742]$ & $0.664 \pm 0.041\ [0.645, 0.683]$ \\
& DFN & $0.751 \pm 0.021\ [0.741, 0.761]$ & $0.750 \pm 0.021\ [0.740, 0.760]$ & $0.705 \pm 0.033\ [0.689, 0.721]$ \\
& GCN & $0.752 \pm 0.028\ [0.739, 0.765]$ & $0.751 \pm 0.029\ [0.737, 0.765]$ & $0.708 \pm 0.043\ [0.688, 0.728]$ \\
& GEDFN & $0.790 \pm 0.025\ [0.778, 0.801]$ & $0.792 \pm 0.024\ [0.781, 0.804]$ & $0.748 \pm 0.032\ [0.733, 0.763]$ \\
& TF-DWGNet & $0.821 \pm 0.023\ [0.810, 0.832]$ & $0.826 \pm 0.022\ [0.816, 0.836]$ & $0.785 \pm 0.033\ [0.769, 0.801]$ \\
& OT-FGNet & $\boldsymbol{0.837 \pm 0.026}\ [0.825, 0.849]$ & $\boldsymbol{0.844 \pm 0.025}\ [0.832, 0.856]$ & $\boldsymbol{0.810 \pm 0.038}\ [0.792, 0.828]$ \\
\midrule
\multirow{7}{*}{UCEC} 
& RF & $0.852 \pm 0.022\ [0.842, 0.862]$ & $0.824 \pm 0.025\ [0.812, 0.836]$ & $0.544 \pm 0.024\ [0.533, 0.555]$ \\
& XGBoost & $0.860 \pm 0.026\ [0.848, 0.872]$ & $0.839 \pm 0.026\ [0.827, 0.851]$ & $0.559 \pm 0.022\ [0.549, 0.569]$ \\
& DFN & $0.842 \pm 0.034\ [0.826, 0.858]$ & $0.837 \pm 0.031\ [0.822, 0.852]$ & $0.566 \pm 0.026\ [0.554, 0.578]$ \\
& GCN & $0.837 \pm 0.038\ [0.819, 0.855]$ & $0.833 \pm 0.035\ [0.817, 0.849]$ & $0.563 \pm 0.033\ [0.548, 0.578]$ \\
& GEDFN & $0.859 \pm 0.024\ [0.848, 0.871]$ & $0.848 \pm 0.022\ [0.838, 0.858]$ & $0.571 \pm 0.018\ [0.562, 0.579]$ \\
& TF-DWGNet & $0.869 \pm 0.038\ [0.851, 0.887]$ & $0.858 \pm 0.034\ [0.842, 0.874]$ & $0.598 \pm 0.056\ [0.572, 0.624]$ \\
& OT-FGNet & $\boldsymbol{0.885 \pm 0.025}\ [0.873, 0.897]$ & $\boldsymbol{0.869 \pm 0.025}\ [0.857, 0.881]$ & $\boldsymbol{0.604 \pm 0.045}\ [0.583, 0.625]$ \\
\midrule
\multirow{7}{*}{KIPAN} 
& RF & $0.953 \pm 0.023\ [0.942, 0.964]$ & $0.953 \pm 0.023\ [0.942, 0.964]$ & $0.943 \pm 0.033\ [0.928, 0.958]$ \\
& XGBoost & $0.952 \pm 0.023\ [0.941, 0.963]$ & $0.952 \pm 0.023\ [0.941, 0.963]$ & $0.942 \pm 0.034\ [0.926, 0.958]$ \\
& DFN & $0.957 \pm 0.017\ [0.949, 0.965]$ & $0.957 \pm 0.017\ [0.949, 0.965]$ & $0.945 \pm 0.024\ [0.934, 0.956]$ \\
& GCN & $0.955 \pm 0.023\ [0.944, 0.966]$ & $0.955 \pm 0.023\ [0.944, 0.966]$ & $0.945 \pm 0.030\ [0.931, 0.959]$ \\
& GEDFN & $0.957 \pm 0.017\ [0.949, 0.965]$ & $0.957 \pm 0.017\ [0.949, 0.965]$ & $0.946 \pm 0.025\ [0.934, 0.957]$ \\
& TF-DWGNet & $\boldsymbol{0.964 \pm 0.017}\ [0.956, 0.972]$ & $\boldsymbol{0.964 \pm 0.017}\ [0.956, 0.972]$ & $\boldsymbol{0.956 \pm 0.024}\ [0.945, 0.967]$ \\
& OT-FGNet & $0.961 \pm 0.020\ [0.952, 0.970]$ & $0.961 \pm 0.020\ [0.952, 0.970]$ & $0.950 \pm 0.029\ [0.936, 0.964]$ \\
\bottomrule
\end{tabular}
\end{table*}

\noindent\textit{\textbf{Model comparison.}} We compare OT-FGNet with six methods: random forests (RF) \cite{Breiman2001RF}, XGBoost \cite{Chen2016XGBoost}, a fully connected deep feedforward network (DFN), a graph convolutional network (GCN) \cite{Kipf2017GCN}, a graph-embedded deep feedforward network (GEDFN) \cite{Kong2018GEDFN}, and TF-DWGNet \cite{Yang2026TFDWGNet}. These methods represent tree-based ensemble learning, conventional deep learning, graph-based learning, and multimodal graph-based fusion, providing a broad comparison of predictive performance.

\noindent\textit{\textbf{Ablation study.}} We compare OT-FGNet with five variants to assess the contributions of transport alignment, joint feature graph construction, graph-embedded feature learning, and the choice of graph construction algorithm. The variants are defined as follows:

\begin{enumerate}
\item $\boldsymbol{\mathrm{FGNet}_{\text{no-ot}}}$ removes transport alignment and directly concatenates the original modality-specific features before joint XGBoost-based graph construction, graph-embedded feature learning, and DFN prediction.

\item $\boldsymbol{\mathrm{OT\text{-}FGNet}_{\text{sep}}}$ retains transport alignment but constructs separate XGBoost-derived feature graphs for $\widetilde{X}_1$, $X_2$, and $\widetilde{X}_3$. The corresponding graph-embedded representations are concatenated for prediction. This variant examines the contribution of joint rather than modality-specific graph construction.

\item $\boldsymbol{\mathrm{OT\text{-}FGNet}_{\text{gcn}}}$ replaces the graph-embedded layer with a graph convolutional layer to evaluate the choice of graph-based prediction architecture.

\item $\boldsymbol{\mathrm{OT\text{-}FGNet}_{\text{bary}}}$ replaces the separate reference-indexed modality representations with a common OT barycenter. An OT barycenter is a distribution that minimizes a weighted sum of transport costs to the input distributions, providing a transport-based notion of their average \cite{Peyre2019OT}. The resulting representation is supplied to XGBoost for feature graph construction, followed by graph-embedded feature learning and DFN prediction. This variant assesses the value of retaining separate modality-specific representations after alignment.

\item $\boldsymbol{\mathrm{OT\text{-}FGNet}_{\text{rf}}}$ replaces XGBoost with random forests for feature graph construction to assess the choice of tree-based graph construction algorithm.
\end{enumerate}

\noindent\textit{\textbf{Sensitivity analysis.}} We examine the sensitivity of OT-FGNet to entropy regularization and transport specification across the three applications. The regularization analysis considers six values of $\gamma$: 1, 0.5, 0.1, 0.05, 0.01, and 0.001, while retaining the default absolute cosine cost and Sinkhorn transport. We further evaluate three alternative transport specifications:

\begin{enumerate}
\item $\boldsymbol{\mathrm{OT\text{-}FGNet}_{\text{corr}}}$ replaces absolute cosine cost with correlation-based cost between feature profiles.

\item $\boldsymbol{\mathrm{OT\text{-}FGNet}_{\text{emd}}}$ replaces entropy-regularized Sinkhorn transport with unregularized discrete OT computed using an Earth Mover's Distance (EMD) solver. Unlike the default formulation, this variant minimizes the total transport cost without an entropy penalty \cite{Peyre2019OT}.

\item $\boldsymbol{\mathrm{OT\text{-}FGNet}_{\text{rmse}}}$ replaces the absolute cosine cost with the root mean squared difference between feature profiles.
\end{enumerate}

\begin{table*}[htbp]
\caption{Ablation study of OT-FGNet and its five variants on BRCA, UCEC, and KIPAN. Values are reported as mean $\pm$ standard deviation [nominal 95\% confidence interval for the mean] over 20 runs. Bold values indicate the results with the highest reported mean for each dataset and metric, including ties. The variants are defined in the text and listed in the same order.}
\label{tab:ablation}
\centering
\begin{tabular}{@{}lllll@{}}
\toprule
\textbf{Dataset} & \textbf{Model} & \textbf{Accuracy} & \textbf{F1-weighted} & \textbf{F1-macro} \\
\midrule
\multirow{6}{*}{BRCA}
& $\mathrm{FGNet}_{\text{no-ot}}$ & $0.810 \pm 0.025\ [0.798, 0.822]$ & $0.818 \pm 0.024\ [0.807, 0.829]$ & $0.783 \pm 0.037\ [0.766, 0.800]$ \\
& $\mathrm{OT\text{-}FGNet}_{\text{sep}}$ & $0.808 \pm 0.023\ [0.797, 0.819]$ & $0.813 \pm 0.024\ [0.802, 0.824]$ & $0.776 \pm 0.036\ [0.759, 0.793]$ \\
& $\mathrm{OT\text{-}FGNet}_{\text{gcn}}$ & $0.786 \pm 0.025\ [0.774, 0.798]$ & $0.793 \pm 0.025\ [0.781, 0.805]$ & $0.758 \pm 0.035\ [0.742, 0.774]$ \\
& $\mathrm{OT\text{-}FGNet}_{\text{bary}}$ & $0.809 \pm 0.031\ [0.794, 0.824]$ & $0.816 \pm 0.030\ [0.802, 0.830]$ & $0.786 \pm 0.043\ [0.766, 0.806]$ \\
& $\mathrm{OT\text{-}FGNet}_{\text{rf}}$ & $0.817 \pm 0.028\ [0.804, 0.830]$ & $0.823 \pm 0.026\ [0.811, 0.835]$ & $0.789 \pm 0.036\ [0.772, 0.806]$ \\
& OT-FGNet & $\boldsymbol{0.837 \pm 0.026}\ [0.825, 0.849]$ & $\boldsymbol{0.844 \pm 0.025}\ [0.832, 0.856]$ & $\boldsymbol{0.810 \pm 0.038}\ [0.792, 0.828]$ \\
\midrule
\multirow{6}{*}{UCEC}
& $\mathrm{FGNet}_{\text{no-ot}}$ & $0.861 \pm 0.030\ [0.847, 0.875]$ & $0.852 \pm 0.027\ [0.839, 0.865]$ & $0.581 \pm 0.032\ [0.566, 0.596]$ \\
& $\mathrm{OT\text{-}FGNet}_{\text{sep}}$ & $0.863 \pm 0.037\ [0.846, 0.880]$ & $0.862 \pm 0.032\ [0.847, 0.877]$ & $\boldsymbol{0.635 \pm 0.075}\ [0.600, 0.670]$ \\
& $\mathrm{OT\text{-}FGNet}_{\text{gcn}}$ & $0.861 \pm 0.029\ [0.847, 0.875]$ & $0.859 \pm 0.027\ [0.846, 0.872]$ & $0.628 \pm 0.079\ [0.591, 0.665]$ \\
& $\mathrm{OT\text{-}FGNet}_{\text{bary}}$ & $0.848 \pm 0.035\ [0.832, 0.864]$ & $0.833 \pm 0.034\ [0.817, 0.849]$ & $0.555 \pm 0.029\ [0.541, 0.569]$ \\
& $\mathrm{OT\text{-}FGNet}_{\text{rf}}$ & $0.871 \pm 0.027\ [0.858, 0.884]$ & $0.864 \pm 0.029\ [0.850, 0.878]$ & $0.612 \pm 0.055\ [0.586, 0.638]$ \\
& OT-FGNet & $\boldsymbol{0.885 \pm 0.025}\ [0.873, 0.897]$ & $\boldsymbol{0.869 \pm 0.025}\ [0.857, 0.881]$ & $0.604 \pm 0.045\ [0.583, 0.625]$ \\
\midrule
\multirow{6}{*}{KIPAN}
& $\mathrm{FGNet}_{\text{no-ot}}$ & $0.960 \pm 0.019\ [0.951, 0.969]$ & $\boldsymbol{0.961 \pm 0.019}\ [0.952, 0.970]$ & $0.949 \pm 0.028\ [0.936, 0.962]$ \\
& $\mathrm{OT\text{-}FGNet}_{\text{sep}}$ & $0.957 \pm 0.020\ [0.948, 0.966]$ & $0.957 \pm 0.020\ [0.948, 0.966]$ & $0.949 \pm 0.027\ [0.936, 0.962]$ \\
& $\mathrm{OT\text{-}FGNet}_{\text{gcn}}$ & $0.949 \pm 0.016\ [0.942, 0.956]$ & $0.949 \pm 0.016\ [0.942, 0.956]$ & $0.940 \pm 0.025\ [0.928, 0.952]$ \\
& $\mathrm{OT\text{-}FGNet}_{\text{bary}}$ & $0.956 \pm 0.017\ [0.948, 0.964]$ & $0.956 \pm 0.017\ [0.948, 0.964]$ & $0.943 \pm 0.028\ [0.930, 0.956]$ \\
& $\mathrm{OT\text{-}FGNet}_{\text{rf}}$ & $0.954 \pm 0.019\ [0.945, 0.963]$ & $0.954 \pm 0.019\ [0.945, 0.963]$ & $0.943 \pm 0.030\ [0.929, 0.957]$ \\
& OT-FGNet & $\boldsymbol{0.961 \pm 0.020}\ [0.952, 0.970]$ & $\boldsymbol{0.961 \pm 0.020}\ [0.952, 0.970]$ & $\boldsymbol{0.950 \pm 0.029}\ [0.936, 0.964]$ \\
\bottomrule
\end{tabular}
\end{table*}

\noindent For the correlation- and RMSE-based variants, Sinkhorn transport with the default regularization parameter $\gamma=0.05$ is retained. The entropy regularization parameter does not apply to the unregularized EMD variant.

\noindent\textit{\textbf{Evaluation metrics.}} We report accuracy, weighted F1 score, and macro F1 score for all experimental comparisons. Accuracy is the proportion of correctly classified test samples. Weighted F1 averages class-specific F1 scores using test-set class proportions, whereas macro F1 assigns equal weight to each class. Reporting these complementary metrics enables assessment of both overall predictive performance and performance across classes with unequal sample sizes. For each metric, we report the mean, standard deviation, and nominal 95\% confidence interval for the mean over 20 repetitions.

\begin{table*}[htbp]
\centering
\caption{Sensitivity of OT-FGNet to entropy regularization and transport specification on BRCA, UCEC, and KIPAN. Values are reported as mean $\pm$ standard deviation [nominal 95\% confidence interval for the mean] over 20 runs. Entropy regularization varies $\gamma$ with absolute cosine cost and Sinkhorn transport, with $\gamma=0.05$ as the default. Alternative transport specifications include correlation and RMSE costs with the default $\gamma$, and unregularized EMD transport. Bold values indicate the mean and standard deviation corresponding to the highest reported mean within each dataset and metric, including ties.}
\label{tab:transport_sensitivity}
\setlength{\tabcolsep}{3pt}
\renewcommand{\arraystretch}{1.08}
\begin{tabular}{@{}llccc@{}}
\toprule
Dataset & Configuration & Accuracy & F1-weighted & F1-macro \\
\midrule
\multirow{11}{*}{BRCA} & \multicolumn{4}{l}{\textit{Entropy regularization}} \\
& $\gamma=1$ & $0.825 \pm 0.032\;[0.810,0.840]$ & $0.832 \pm 0.030\;[0.818,0.846]$ & $0.796 \pm 0.042\;[0.776,0.816]$ \\
& $\gamma=0.5$ & $0.829 \pm 0.030\;[0.815,0.843]$ & $0.836 \pm 0.028\;[0.823,0.849]$ & $0.801 \pm 0.039\;[0.783,0.819]$ \\
& $\gamma=0.1$ & $0.830 \pm 0.023\;[0.819,0.841]$ & $0.838 \pm 0.022\;[0.828,0.848]$ & $0.805 \pm 0.032\;[0.790,0.820]$ \\
& $\gamma=0.05$ (default) & $\boldsymbol{0.837 \pm 0.026}\;[0.825,0.849]$ & $\boldsymbol{0.844 \pm 0.025}\;[0.832,0.856]$ & $\boldsymbol{0.810 \pm 0.038}\;[0.792,0.828]$ \\
& $\gamma=0.01$ & $0.831 \pm 0.027\;[0.818,0.844]$ & $0.838 \pm 0.025\;[0.826,0.850]$ & $0.807 \pm 0.037\;[0.790,0.824]$ \\
& $\gamma=0.001$ & $0.816 \pm 0.026\;[0.804,0.828]$ & $0.823 \pm 0.025\;[0.811,0.835]$ & $0.788 \pm 0.038\;[0.770,0.806]$ \\
& \multicolumn{4}{l}{\textit{Alternative transport specifications}} \\
& $\mathrm{OT\text{-}FGNet}_{\text{corr}}$ & $0.827 \pm 0.032\;[0.812,0.842]$ & $0.835 \pm 0.031\;[0.820,0.850]$ & $0.803 \pm 0.042\;[0.783,0.823]$ \\
& $\mathrm{OT\text{-}FGNet}_{\text{emd}}$ & $0.816 \pm 0.023\;[0.805,0.827]$ & $0.822 \pm 0.021\;[0.812,0.832]$ & $0.786 \pm 0.032\;[0.771,0.801]$ \\
& $\mathrm{OT\text{-}FGNet}_{\text{rmse}}$ & $0.823 \pm 0.021\;[0.813,0.833]$ & $0.830 \pm 0.021\;[0.820,0.840]$ & $0.793 \pm 0.031\;[0.778,0.808]$ \\
\midrule
\multirow{11}{*}{UCEC} & \multicolumn{4}{l}{\textit{Entropy regularization}} \\
& $\gamma=1$ & $0.870 \pm 0.036\;[0.853,0.887]$ & $0.854 \pm 0.037\;[0.837,0.871]$ & $0.588 \pm 0.054\;[0.563,0.613]$ \\
& $\gamma=0.5$ & $0.877 \pm 0.030\;[0.863,0.891]$ & $0.861 \pm 0.030\;[0.847,0.875]$ & $0.594 \pm 0.050\;[0.571,0.617]$ \\
& $\gamma=0.1$ & $0.877 \pm 0.033\;[0.862,0.892]$ & $0.861 \pm 0.033\;[0.846,0.876]$ & $0.598 \pm 0.063\;[0.569,0.627]$ \\
& $\gamma=0.05$ (default) & $\boldsymbol{0.885 \pm 0.025}\;[0.873,0.897]$ & $\boldsymbol{0.869 \pm 0.025}\;[0.857,0.881]$ & $0.604 \pm 0.045\;[0.583,0.625]$ \\
& $\gamma=0.01$ & $0.881 \pm 0.024\;[0.870,0.892]$ & $0.864 \pm 0.024\;[0.853,0.875]$ & $0.591 \pm 0.045\;[0.570,0.612]$ \\
& $\gamma=0.001$ & $0.873 \pm 0.030\;[0.859,0.887]$ & $0.859 \pm 0.031\;[0.844,0.874]$ & $0.599 \pm 0.060\;[0.571,0.627]$ \\
& \multicolumn{4}{l}{\textit{Alternative transport specifications}} \\
& $\mathrm{OT\text{-}FGNet}_{\text{corr}}$ & $0.881 \pm 0.034\;[0.865,0.897]$ & $0.866 \pm 0.033\;[0.851,0.881]$ & $\boldsymbol{0.614 \pm 0.074}\;[0.579,0.649]$ \\
& $\mathrm{OT\text{-}FGNet}_{\text{emd}}$ & $0.869 \pm 0.024\;[0.858,0.880]$ & $0.852 \pm 0.024\;[0.841,0.863]$ & $0.577 \pm 0.037\;[0.560,0.594]$ \\
& $\mathrm{OT\text{-}FGNet}_{\text{rmse}}$ & $0.869 \pm 0.032\;[0.854,0.884]$ & $0.854 \pm 0.028\;[0.841,0.867]$ & $0.580 \pm 0.036\;[0.563,0.597]$ \\
\midrule
\multirow{11}{*}{KIPAN} & \multicolumn{4}{l}{\textit{Entropy regularization}} \\
& $\gamma=1$ & $0.955 \pm 0.018\;[0.947,0.963]$ & $0.955 \pm 0.018\;[0.947,0.963]$ & $0.942 \pm 0.027\;[0.929,0.955]$ \\
& $\gamma=0.5$ & $0.953 \pm 0.019\;[0.944,0.962]$ & $0.953 \pm 0.019\;[0.944,0.962]$ & $0.942 \pm 0.029\;[0.928,0.956]$ \\
& $\gamma=0.1$ & $0.952 \pm 0.022\;[0.942,0.962]$ & $0.952 \pm 0.022\;[0.942,0.962]$ & $0.942 \pm 0.031\;[0.927,0.957]$ \\
& $\gamma=0.05$ (default) & $\boldsymbol{0.961 \pm 0.020}\;[0.952,0.970]$ & $\boldsymbol{0.961 \pm 0.020}\;[0.952,0.970]$ & $\boldsymbol{0.950 \pm 0.029}\;[0.936,0.964]$ \\
& $\gamma=0.01$ & $0.960 \pm 0.019\;[0.951,0.969]$ & $\boldsymbol{0.961 \pm 0.019}\;[0.952,0.970]$ & $\boldsymbol{0.950 \pm 0.029}\;[0.936,0.964]$ \\
& $\gamma=0.001$ & $0.953 \pm 0.019\;[0.944,0.962]$ & $0.953 \pm 0.019\;[0.944,0.962]$ & $0.942 \pm 0.026\;[0.930,0.954]$ \\
& \multicolumn{4}{l}{\textit{Alternative transport specifications}} \\
& $\mathrm{OT\text{-}FGNet}_{\text{corr}}$ & $0.953 \pm 0.018\;[0.945,0.961]$ & $0.953 \pm 0.018\;[0.945,0.961]$ & $0.941 \pm 0.025\;[0.929,0.953]$ \\
& $\mathrm{OT\text{-}FGNet}_{\text{emd}}$ & $0.959 \pm 0.021\;[0.949,0.969]$ & $0.959 \pm 0.021\;[0.949,0.969]$ & $0.947 \pm 0.030\;[0.933,0.961]$ \\
& $\mathrm{OT\text{-}FGNet}_{\text{rmse}}$ & $0.952 \pm 0.019\;[0.943,0.961]$ & $0.952 \pm 0.019\;[0.943,0.961]$ & $0.940 \pm 0.027\;[0.927,0.953]$ \\
\bottomrule
\end{tabular}
\end{table*}

\section{Results and Discussion}

\subsection{Predictive Performance}

Table~\ref{tab:classification} demonstrates the strong overall predictive performance of OT-FGNet across the three multi-omics classification applications. Compared with the six competing models, OT-FGNet achieves the highest mean accuracy, weighted F1, and macro F1 on both BRCA and UCEC, and the second-highest mean performance across all three metrics on KIPAN. These results suggest that the proposed fusion framework improves overall classification while also providing gains when performance is evaluated with equal weight assigned to each class.

On BRCA, OT-FGNet achieves a mean accuracy of 0.837, a weighted F1 of 0.844, and a macro F1 of 0.810. Relative to TF-DWGNet, the strongest competing model across these metrics, the corresponding improvements are 0.016, 0.018, and 0.025. The larger gain in macro F1 is particularly relevant to this five-class classification problem, where subtype frequencies differ substantially. While TF-DWGNet learns separate modality-specific feature graphs and subsequently combines their representations through tensor fusion, OT-FGNet introduces feature-level alignment before joint graph construction, providing an alternative mechanism for learning cross-modality relationships.
On UCEC, OT-FGNet achieves a mean accuracy of 0.885, a weighted F1 of 0.869, and a macro F1 of 0.604, exceeding TF-DWGNet by 0.016, 0.011, and 0.006, respectively. OT-FGNet also exhibits smaller standard deviations than TF-DWGNet across all three metrics. Given the substantial class imbalance in UCEC, the improvement in macro F1 complements the gains in overall accuracy, although classification performance remains more challenging when equal weight is assigned to each class. On KIPAN, OT-FGNet achieves a mean accuracy of 0.961, a weighted F1 of 0.961, and a macro F1 of 0.950. These results are comparable to those of TF-DWGNet and exceed those of the remaining five competing methods. Notably, KIPAN represents a relatively easier classification task, as reflected by the consistently high predictive performance across all evaluated methods, leaving less room for further improvement.

Overall, OT-FGNet achieves superior mean predictive performance on BRCA and UCEC and remains highly competitive on KIPAN. These findings support the effectiveness of combining transport-based feature alignment with joint supervised feature graph learning for multimodal prediction.

\subsection{Ablation Study Results}

Table~\ref{tab:ablation} compares the complete OT-FGNet model with its five variants to assess the contributions of transport alignment, joint feature graph construction, and graph-embedded feature learning. The complete model achieves the highest mean accuracy across all three datasets and the highest or tied-highest mean in five of the six F1 score comparisons.

\noindent (1) \textit{Effect of OT alignment.} Removing transport alignment, as in FGNet$_{\text{no-ot}}$, reduces mean accuracy by 0.027, 0.024, and 0.001 on BRCA, UCEC, and KIPAN, respectively. The more pronounced improvements on BRCA and UCEC suggest that representing heterogeneous modalities through a common reference feature index can facilitate subsequent supervised graph learning. The smaller difference on KIPAN indicates that the benefit of transport alignment may depend on the predictive information already available in the original feature spaces.

\noindent (2) \textit{Effect of joint feature graph construction.} Compared with OT-FGNet$_{\text{sep}}$, which constructs separate modality-specific feature graphs, OT-FGNet improves mean accuracy by 0.029, 0.022, and 0.004 on BRCA, UCEC, and KIPAN, respectively. These results support the value of jointly modeling within- and cross-modality feature relationships after alignment. However, OT-FGNet$_{\text{sep}}$ achieves a higher macro F1 on UCEC, suggesting that separate graph construction may retain modality-specific information that is useful for class-balanced prediction in certain settings.

\noindent (3) \textit{Effect of graph-embedded feature learning.} Replacing the graph-embedded layer with a graph convolutional layer, as in OT-FGNet$_{\text{gcn}}$, reduces mean accuracy by 0.051, 0.024, and 0.012 across the three datasets, respectively. The graph-embedded architecture also achieves higher weighted F1 across all three applications. These findings support the use of graph-constrained neural connections for feature learning over the evaluated graph convolutional alternative.

\noindent (4) \textit{Effect of the alignment strategy.} OT-FGNet outperforms OT-FGNet$_{\text{bary}}$ across all three datasets and all three evaluation metrics. In contrast to combining modalities into a common OT barycenter, the proposed alignment retains separate modality-specific representations indexed by the reference features. The observed improvements support preserving modality-specific information while enabling joint feature graph construction.

\noindent (5) \textit{Effect of the graph construction algorithm.} Compared with OT-FGNet$_{\text{rf}}$, the XGBoost-based graph construction improves mean accuracy by 0.020, 0.014, and 0.007 on BRCA, UCEC, and KIPAN, respectively. The corresponding improvements in weighted F1 across all three datasets favor XGBoost as the graph construction algorithm within the proposed framework.

Together, these findings support the combined contributions of OT alignment, joint feature graph construction, and graph-embedded feature learning, with the complete OT-FGNet model providing the strongest overall predictive performance among the evaluated ablation configurations.

\subsection{Sensitivity Analysis Results}

Table~\ref{tab:transport_sensitivity} presents the sensitivity of OT-FGNet to entropy regularization and alternative transport specifications across the three applications.

\noindent (1) \textit{Sensitivity to entropy regularization.} Among the six evaluated regularization values, the default $\gamma=0.05$ achieves the highest or tied-highest mean accuracy, weighted F1, and macro F1 in all three applications. Across the tested values $\gamma\in\{0.5,0.1,0.05,0.01\}$, mean accuracy varies by at most 0.009 within each dataset, indicating relatively stable predictive performance over several moderate regularization choices. In comparison, the two extreme values, $\gamma=1$ and $\gamma=0.001$, consistently yield lower mean performance than the default setting across all three metrics and datasets. These findings suggest that a moderate degree of entropy regularization provides a useful balance between preserving the feature relationships encoded by the transport cost and allowing information to be distributed across reference features.

\noindent (2) \textit{Sensitivity to transport specifications.} Across all evaluated transport configurations, the default specification achieves the highest mean accuracy across all three datasets and the highest or tied-highest mean in five of the six F1 score comparisons. The consistently higher mean accuracy and F1 scores of the default specification relative to OT-FGNet$_{\text{emd}}$ support the use of entropy-regularized rather than unregularized transport in the proposed framework. Similarly, the improvements over OT-FGNet$_{\text{rmse}}$ suggest that feature-profile similarity based on absolute cosine dissimilarity is more effective than the evaluated magnitude-based discrepancy for these applications. The correlation-based cost also provides competitive performance, particularly on UCEC, where OT-FGNet$_{\text{corr}}$ achieves a higher macro F1 of 0.614 compared with 0.604 for the default specification. Nevertheless, the absolute cosine cost yields higher mean accuracy and weighted F1 across all three datasets. Unlike correlation-based similarity, cosine similarity compares feature profiles without centering them, thereby retaining information associated with their relative levels after preprocessing.

Overall, the sensitivity analysis supports the selected transport configuration combining absolute cosine cost, Sinkhorn transport, and moderate entropy regularization with $\gamma=0.05$. These empirical findings motivate the default configuration while allowing alternative transport specifications to be considered for applications with different feature characteristics.

\subsection{Feature Attribution and Interpretability}

An important advantage of OT-FGNet is its ability to connect feature importance derived from the learned graph-constrained weights to the original variables despite heterogeneous feature spaces. Through transport-based back-attribution, importance scores are expressed in terms of the original DNA methylation, mRNA, and miRNA features, enabling feature ranking without requiring predefined one-to-one correspondences across modalities.

We use BRCA as an illustrative example to examine the biological relevance of the features prioritized by OT-FGNet, with the same feature attribution procedure applicable to UCEC and KIPAN. Feature importance scores are averaged across the 20 repetitions to obtain the overall feature rankings. Among the 30 highest-ranked features in BRCA, several are consistent with established breast cancer biology. For example, elevated expression of \textit{FOXC1} has been validated as a diagnostic marker of basal-like breast cancer across multiple cohorts \cite{Jensen2015FOXC1}, whereas \textit{ESR1}, which encodes estrogen receptor alpha, is a key molecular marker of luminal breast cancer \cite{TCGA2012BRCA}. Another highly ranked gene, \textit{GREB1}, functions as an estrogen receptor coactivator and plays an important role in estrogen receptor-mediated transcription \cite{Mohammed2013GREB1}.

The identification of features associated with distinct breast cancer subtypes provides supportive evidence of the biological relevance of the importance scores derived by OT-FGNet. Although comprehensive biological validation is beyond the methodological scope of this study, the proposed attribution procedure provides a basis for prioritizing potentially informative molecular features and guiding downstream biological investigations. The resulting scores should be interpreted as model-based connection importance rather than evidence of causal relationships or confirmed mechanistic drivers.

\section{Conclusion}

We have developed OT-FGNet, an interpretable multimodal data fusion framework for prediction from heterogeneous modalities measured on matched subjects. The framework connects normalized feature-level optimal transport with joint directed weighted feature graph construction, graph-embedded feature learning, and a residual deep feedforward network for prediction. Its reference-indexed alignment accommodates unequal feature dimensions without requiring predefined one-to-one feature correspondences while retaining separate modality-specific representations for joint graph learning. 

The mathematical characterization establishes the convex combination and range preservation properties of OT alignment and, under uniform feature masses, sample-wise mean preservation and contraction under convex functions. In particular, the exact variance reduction across features quantifies the averaging effect induced by the transport alignment. The accompanying transport-based attribution procedure connects importance in the aligned representation to the original variables while conserving total importance within each modality. Empirical evaluations on three multi-omics cancer classification datasets demonstrate the overall predictive advantages of OT-FGNet over representative existing methods. Ablation studies support the combined contributions of transport alignment, joint feature graph construction, and graph-embedded feature learning, with the complete model achieving the highest mean accuracy among the evaluated ablation variants across all three applications. Sensitivity analyses further support the selected transport configuration combining absolute cosine cost, Sinkhorn transport, and moderate entropy regularization, with the default specification achieving the highest mean accuracy across all three datasets and the highest or tied-highest mean in most F1 score comparisons.

By connecting mathematically characterized optimal transport alignment, supervised feature graph learning, deep neural prediction, and interpretation in the original feature spaces, OT-FGNet provides a principled framework for interpretable fusion of heterogeneous high-dimensional multimodal data.

\section*{Data and Code Availability}
The original datasets analyzed in this study are publicly available through the TCGA Broad GDAC Firehose portal (\url{https://gdac.broadinstitute.org/}). Data preprocessing follows the procedure described in \cite{Lu2023DynamicLearning}. 
The harmonized datasets (BRCA, UCEC, and KIPAN), together with the implementation and code of OT-FGNet, will be made available upon publication.

\begin{acks}
This research is partially supported by the National Institute of General Medical Sciences of the National Institutes of Health (NIH/NIGMS) under Award P20GM104420. The content is solely the responsibility of the authors and does not necessarily represent the official views of the National Institutes of Health.
\end{acks}


\bibliographystyle{main}
\bibliography{main}

\end{document}